\documentclass{article}

\usepackage{microtype}
\usepackage{graphicx}
\usepackage{subcaption}
\usepackage{booktabs} %
\usepackage{xcolor}
\definecolor{pctbetter}{HTML}{1C5CAB}
\definecolor{pctworse}{HTML}{B8461B}
\definecolor{pctreuse}{HTML}{2E7D32} %
\usepackage{colortbl}
\definecolor{tailshade}{HTML}{E9E9E5}
\newcolumntype{B}{>{\scriptsize\color{pctbetter}}l}

\usepackage{hyperref}

\usepackage[preprint]{icml2026}
\hypersetup{pdfsubject={}}

\usepackage{amsmath}
\usepackage{amssymb}
\usepackage{mathtools}
\usepackage{amsthm}

\usepackage[capitalize,noabbrev]{cleveref}

\theoremstyle{plain}

\theoremstyle{definition}

\theoremstyle{remark}

\usepackage[textsize=tiny]{todonotes}

\icmltitlerunning{Don't Restart the Loop: Carrying State in Looped Diffusion Language Models}

\begin{document}

\twocolumn[
  \icmltitle{Don't Restart the Loop: Carrying State in Looped Diffusion Language Models}

  \begin{icmlauthorlist}
    \icmlauthor{Emmanouil Angelis}{hai,tum,mcml}
    \icmlauthor{Tobias H{\"o}ppe}{hai,tum,mcml}
    \icmlauthor{Vincent Pauline}{hai,tum,mcml}
    \icmlauthor{Kalyan Varma Nadimpalli}{hai,tum,mcml}
    \icmlauthor{Stefan Bauer}{hai,tum,mcml}
  \end{icmlauthorlist}

  \icmlaffiliation{hai}{Helmholtz AI, Munich, Germany}
  \icmlaffiliation{tum}{Technical University of Munich, Munich, Germany}
  \icmlaffiliation{mcml}{Munich Center for Machine Learning, Munich, Germany}

  \icmlcorrespondingauthor{Emmanouil Angelis}{emmanouil.angelis@helmholtz-munich.de}

  \icmlkeywords{Diffusion Language Models, Looped Transformers, Machine Learning}

  \vskip 0.3in
]

\printAffiliationsAndNotice{}  %

\begin{abstract}
Looped diffusion language models combine masked diffusion, which unmasks a sequence over many denoising steps, with looped transformers, which apply the same block of layers several times.
They iterate along two axes, over denoising steps and over loop iterations within each step, and along each, more iterations buy quality at the cost of speed.
In their standard form, however, both axes meet the same bottleneck: only the partially unmasked sequence passes from one denoising step to the next, while the final hidden states and predictions at the positions that stay masked, and the state of the loop, are discarded.
Carries relieve this bottleneck by passing the discarded state on to the next step: horizontal carries, developed for non-looped models, pass on the final hidden states or predictions, and a vertical carry starts the next step's loop from where the previous one ended.
Our main goal is to study the two carries separately and, above all, in combination, which the doubly iterative nature of looped diffusion models makes natural.
To obtain models suited to evaluating carries on challenging generative tasks, we first compare looped and non-looped models trained from scratch in the standard language-modeling setting at up to 1.3B parameters.
As for autoregressive models, looping improves likelihood and every downstream task, most of all math and reasoning.
We find that horizontal carries improve quality when denoising steps are many and that the vertical carry lets the model loop less; together, on unconditional generation and on mathematical reasoning (GSM8K), they give the best quality at a lower cost per denoising step.
\end{abstract}

\section{Introduction}
\label{sec:intro}

Recently, diffusion language models have emerged as an alternative to autoregressive generation \citep{austin2021d3pm,lou2024sedd,sahoo2024mdlm,shi2024md4}.
Instead of producing one token at a time from left to right, a masked diffusion model starts from a fully masked sequence and unmasks it over a series of denoising steps, which lets it generate several tokens in parallel and trade the number of steps for quality.
Such models have been scaled to billions of parameters with performance competitive with autoregressive models of similar size \citep{nie2025llada}.

In parallel, looped transformers have gained renewed attention as a way to scale computation without scaling parameters \citep{dehghani2019universal,geiping2025huginn,zhu2025ouro,parcae2026}.
They apply the same block of layers several times, which increases depth at a fixed parameter count, and looping is known to help autoregressive models on math and reasoning \citep{saunshi2025latent,kapl2026growing}.

Combining the two gives looped diffusion language models \citep{lee2026loopmdm,cofre2026,fang2026alodlm}, which iterate along two orthogonal axes: horizontally over denoising steps, and vertically over loop iterations within each step (\cref{fig:concept}).
Along each axis, more iterations buy quality at the cost of speed.
In the standard formulation, however, both axes meet the same bottleneck at the end of each denoising step, where tokens are sampled.
The next step receives only the resulting partially masked sequence, so what the model has computed along either axis does not accumulate across steps.
Along the horizontal axis, the step keeps only the tokens it unmasks, discarding its final hidden states and predictions at the positions that stay masked.
Along the vertical axis, it discards its final loop state, and the next step's loop starts again from zeros or a random draw \citep{lee2026loopmdm,carballo2026rmdm,fang2026alodlm}.

This bottleneck already limits models that iterate along a single axis.
For non-looped diffusion models, several methods relieve it by feeding the previous step's prediction or final hidden state into the next step, under names such as self-conditioning, feedback or recurrence across steps \citep{chen2022analogbits,jo2025loopholing,softmasked2025,rcd2026,relay2026,scmdm2026}; we call this a horizontal carry.
A looped model loses more at every step: besides its prediction, it discards its loop state, on which it spends most of its compute.
Starting the next step's loop from this state, as CoFRe does \citep{cofre2026}, is a vertical carry.
The two carries were proposed separately, and their combination has not been studied.

In this work, we examine carries in looped diffusion language models, both separately and in combination: since the model discards computation in two places, one per axis, a carry along one axis leaves room for further gains from the other.
As both axes trade quality for speed, we judge the carries by what they buy, either better quality with the same number of iterations or the same quality with fewer.

Before turning to carries, we revisit how looped diffusion models are trained from scratch: so far, they have had fewer than 200M parameters, with gains over non-looped baselines shown mainly in perplexity or on toy-like tasks \citep{lee2026loopmdm,carballo2026rmdm,cofre2026}, whereas we train and test them in the standard language-modeling setting at a larger scale, up to 1.3B.
Beyond reproducing the benefits of looping in this more realistic setting, this gives us models capable enough to test carries on demanding downstream generative tasks.
Accordingly, our study has two parts:
\begin{itemize}
\item \textbf{Looped vs.\ non-looped diffusion models.} We train looped and non-looped models of the same size from scratch on the same data, at 370M and 1.3B parameters, and compare them in a controlled way, with a focus on math and reasoning (\cref{sec:results-scale}).
As for autoregressive models \citep{saunshi2025latent,kapl2026growing}, looping improves likelihood and every downstream task, most of all math and reasoning.
\item \textbf{Horizontal and vertical carries, separately and combined.} We evaluate the carries on unconditional generation in the standard OpenWebText setting at 170M, and on mathematical reasoning (GSM8K) at 1.3B (\cref{sec:results-carry}).
Horizontal carries help with many denoising steps, the vertical carry lets the model loop less, and the two together give the best quality at a lower cost per step.
\end{itemize}

\section{Background}
\label{sec:background}

\subsection{Masked Diffusion Language Models}
\label{sec:bg-mdlm}

Masked diffusion language models \citep{austin2021d3pm,lou2024sedd,sahoo2024mdlm,shi2024md4} corrupt a sequence $x_0$ by replacing each token independently with a \texttt{[MASK]} token with probability $t \in [0,1]$, and train a denoiser $p_\theta$ to predict the original tokens at the masked positions.
With a linear masking schedule, the training objective is an upper bound on the negative log-likelihood,
\begin{equation}
\mathcal{L}(\theta) = \mathbb{E}_{t \sim \mathcal{U}(0,1)}\, \mathbb{E}_{x_t} \Big[ \frac{1}{t} \sum_{i : x_t^i = \texttt{[MASK]}} - \log p_\theta(x_0^i \mid x_t) \Big],
\label{eq:elbo}
\end{equation}
which we refer to as the ELBO.
Generation starts from a fully masked sequence and runs $T$ denoising steps.
Each step predicts every masked position and unmasks some of them, either at random positions, as in ancestral sampling \citep{sahoo2024mdlm}, or at the positions the model is most confident about \citep{nie2025llada}; unmasked tokens are never masked again.
Masked diffusion models have been scaled to billions of parameters \citep{nie2025llada}.
Between two steps, everything the model computed is discarded except the tokens it unmasked; \cref{sec:bg-carry} reviews methods that keep more.

\subsection{Looped Transformers}
\label{sec:bg-looped}

A looped transformer applies the same blocks repeatedly, so its depth can grow without adding parameters \citep{dehghani2019universal}.
Looping helps on algorithmic and reasoning tasks \citep{giannou2023looped,yang2023looped,saunshi2025latent}, and it has been scaled to language-model pretraining as a way to spend more computation per token \citep{geiping2025huginn,zhu2025ouro,parcae2026}.
Most recent models loop only the middle of the network, between a prelude and a coda, and inject the prelude output at every iteration (\cref{sec:method-ldlm}).
The number of loop iterations can be changed at inference, which trades computation for quality.

\subsection{Carrying Information Across Denoising Steps}
\label{sec:bg-carry}

We call a \emph{carry} any quantity that a diffusion model computes at one denoising step and passes to the next, in addition to the tokens it unmasked.
Self-conditioning \citep{chen2022analogbits} introduced this idea for continuous diffusion by feeding the previous estimate of the clean data back as an input.
For masked diffusion language models, recent methods carry either the final hidden state \citep{jo2025loopholing,relay2026}, a separate recurrent memory \citep{metastate2026}, or the predicted distribution \citep{rcd2026,softmasked2025,scmdm2026}, and they describe the mechanism variously as self-conditioning, feedback, or recurrence across steps; \citet{law2026}, for example, view Loopholing as self-conditioning.
Autoregressive models have analogous mechanisms that feed hidden states back across decoding steps \citep{mozer2026recirculation,wang2026fullbandwidth}.
All of these methods were designed for, and evaluated on, models without loops.
We use \emph{carry} as an umbrella term for them and call them horizontal carries, to distinguish them from the vertical carry that only a looped model can have (\cref{sec:method-carry}).

\subsection{Looped Diffusion Language Models}
\label{sec:bg-related}

Several concurrent works loop masked diffusion models.
LoopMDM \citep{lee2026loopmdm} loops two middle layers of a 170M model and compares looped and non-looped models at equal training compute.
R-MDM \citep{carballo2026rmdm} loops a shared block with supervision after every iteration and an adaptive exit, in models of up to 161M parameters on puzzles and math.
ALoDLM \citep{fang2026alodlm} initializes 1.7B and 8B looped diffusion models from pretrained autoregressive models and adds a per-token exit.
These models restart the loop at every denoising step.
CoFRe \citep{cofre2026} instead reuses the loop state across steps, introducing full reuse and three-state reuse (3SR), the two vertical carries we examine, together with a cross-step consistency loss, at 170M on OpenWebText.
We compare specifically against CoFRe in \cref{app:cofre}, where we show that CoFRe optimizes for speed, and we optimize for quality.
Its gains appear with few denoising steps, whereas we target settings with few tokens revealed per step, where samples are good and answers correct, since we want to measure what looping does for math and reasoning.

Our work differs from these in two ways, matching the two parts of our study:
\begin{itemize}
\item We compare looped and non-looped models in a controlled way, in the standard language-modeling setting.
Prior comparisons use at most 170M parameters, with gains shown mainly in perplexity or on puzzles and synthetic math; ALoDLM is larger, but it is adapted from an autoregressive model rather than trained from scratch.
We train both kinds of models from scratch on the same data, at up to 1.3B parameters.
\item We study horizontal and vertical carries, separately and in combination.
Horizontal carries were developed for non-looped models, and CoFRe introduced the vertical carry without them; we apply the horizontal carries to looped models and examine how the two combine, the focus of this work.
\end{itemize}

\section{Method}
\label{sec:method}

\begin{figure*}[t]
\centering
\includegraphics[width=\textwidth]{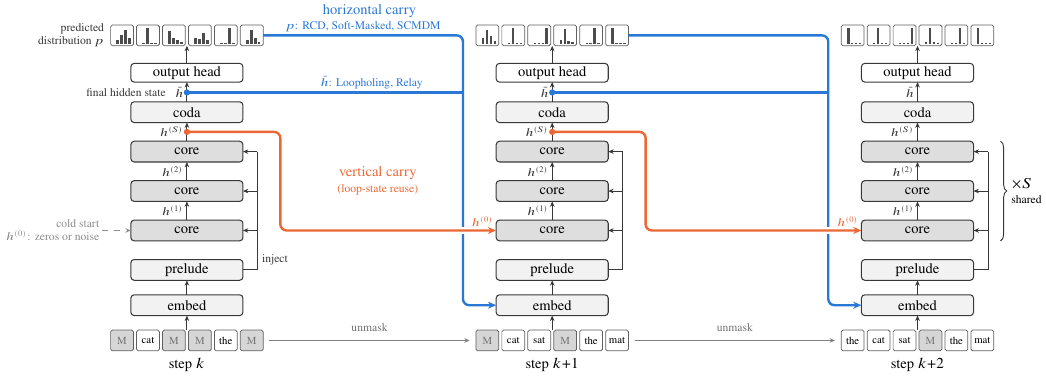}
\caption{Looped diffusion language models iterate in two directions.
Across denoising steps (horizontal), each step takes a partially masked sequence and unmasks some tokens.
Within a step (vertical), a prelude encodes the embedded tokens, a weight-shared core runs $S$ times on the loop state $h^{(s)}$ with the prelude output injected at every iteration, a coda maps $h^{(S)}$ to the final hidden state $\bar h$, and an output head maps $\bar h$ to the predicted distribution $p$.
Horizontal carry (blue) feeds step $k$'s $\bar h$ or $p$ into step $k{+}1$'s input embedding.
Vertical carry (orange) starts step $k{+}1$'s loop from step $k$'s final loop state $h^{(S)}$ instead of a cold start (dashed).}
\label{fig:concept}
\end{figure*}

A looped diffusion language model iterates in two directions: horizontally over denoising steps and vertically over loop iterations inside each step (\cref{fig:concept}).
Each direction has its own state, and each state can be carried from one denoising step to the next.
We first describe the looped model (\cref{sec:method-ldlm}) and then the two carries (\cref{sec:method-carry}).

\subsection{Looped Diffusion Language Models}
\label{sec:method-ldlm}

\paragraph{Architecture.}
We use the prelude--core--coda design introduced by Huginn \citep{geiping2025huginn}, in which only the middle of the network is looped; it is the common choice in recent looped language models \citep{bae2025mor,koishekenov2025etd,mcleish2025retrofitted,mechanistic2026looped,schwethelm2026isodepth,zeitoun2026hyperloop}.
A token sequence $x$ is embedded, $E(x)$, and passed through a prelude $P$ of $n_p$ transformer blocks, giving $e = P(E(x))$.
A recurrent core $R$ of $n_r$ blocks is then applied $S$ times to a loop state $h^{(s)} \in \mathbb{R}^{L \times d}$, with $e$ injected at every iteration:
\begin{equation}
h^{(s+1)} = R\big(\bar A \odot h^{(s)} + \Delta \odot (B e)\big), \quad s < S,
\label{eq:injection}
\end{equation}
where $\bar A = \exp(-\Delta \odot \exp(a))$, $\Delta = \operatorname{softplus}(\delta)$, the per-channel vectors $a$ and $\delta$ are learned, and $B$ is a learned matrix.
This injection follows Parcae \citep{parcae2026}, which keeps the loop stable by constraining the state transition $\bar A$ and has been independently re-implemented and verified as a strong stabilization mechanism at up to 1.6B parameters \citep{huang2026loopedparttwo}.
A linear readout of $h^{(S)}$ is passed through a coda of $n_c$ blocks, giving the final hidden state $\bar h$, and an output head maps $\bar h$ to a distribution over the vocabulary at every position.
When looping state carry is absent, the initial state $h^{(0)}$ is a cold start, either zeros or a fresh random draw at every forward pass (\cref{sec:results-scale,sec:results-genppl}).
The non-looped baseline uses the same $n_p + n_r + n_c$ distinct blocks applied once, so both models have the same number of parameters up to the injection and readout ($< 1\%$).

\paragraph{Training.}
The model is trained with the masked diffusion objective \citep{sahoo2024mdlm}, computed once on the output of the coda; there is no loss on intermediate loop iterations and no time conditioning.
The number of loop iterations is drawn at random at every training step from a Poisson-based distribution, and gradients flow only through the last few iterations (truncated backpropagation through the loop; the exact schemes of each setting are in \cref{app:details}).
At inference, $S$ is fixed; we use $S = 8$ unless stated otherwise.

\paragraph{Inference cost.}
We measure inference compute in block passes: one denoising step costs $n_p + S\, n_r + n_c$ passes through a transformer block, against $n_p + n_r + n_c$ for the non-looped baseline, and a generation with $T$ steps costs $T$ times as much.
The number of denoising steps strongly affects sample quality for every model, so we compare models at a fixed $T$ and vary the number of loop iterations $S$, that is, the effective depth of each step.
For example, the 1.3B model ($n_p = n_r = n_c = 8$) uses 80 block passes per step at $S = 8$ and 32 at $S = 2$, against 24 for its non-looped baseline.

\subsection{Horizontal and Vertical Carry}
\label{sec:method-carry}

Let $x^k$ be the partially masked sequence at denoising step $k$, $M^k$ its masked positions, $p^k_i$ the predicted distribution at position $i$, $\bar h^k_i$ the final hidden state, and $h^{(S),k}$ the final loop state.
A carry passes one of these quantities from step $k-1$ to step $k$.
Both kinds of carry thus come from the previous denoising step, but they enter the loop of \cref{eq:injection} through its two separate inputs: a horizontal carry changes the input embedding, and with it the prelude output $e$ that is injected at every loop iteration, whereas a vertical carry sets the initial loop state $h^{(0)}$ from which the iteration starts.
At the first step there is no previous step, and each method uses a fixed null carry; this convention affects results, and we follow each method's training convention (\cref{app:details}).

\paragraph{Horizontal carry.}
A horizontal carry changes the input embedding of step $k$ using a quantity computed at step $k-1$, so it applies to looped and non-looped models alike.
We study five methods from the literature, which carry either the final hidden state or the predicted distribution:
\begin{itemize}
\item \textbf{Loopholing} \citep{jo2025loopholing} and \textbf{Relay} \mbox{\citep{relay2026}} add the normalized final hidden state to the embedding at every position, $\tilde e^k_i = E(x^k_i) + \mathrm{LN}(\bar h^{k-1}_i)$, with a zero-initialized layer norm. They differ mainly in training: Relay backpropagates into the pass that produces the carry, whereas Loopholing detaches it.
\item \textbf{RCD} \citep{rcd2026} and \textbf{Soft-Masked} \citep{softmasked2025} replace the mask embedding at masked positions $i \in M^k$ by a mixture with the expected embedding under the previous prediction, $\tilde e^k_i = (1 - \lambda_i) E(\texttt{[MASK]}) + \lambda_i \sum_j p^{k-1}_{ij} E(j)$, with $\lambda_i$ set by the entropy of $p^{k-1}_i$ (RCD) or by a learned gate over the top-3 tokens (Soft-Masked).
\item \textbf{SCMDM} \citep{scmdm2026} projects the previous prediction and fuses it with the token embedding at every position, $\tilde e^k_i = W [E(x^k_i); U p^{k-1}_i]$.
\end{itemize}
All five are trained with an extra forward pass per update that produces the carry, from the model itself or, for RCD, from a frozen reference model.
We add each carry to a trained looped model by continued training; the exact form, parameter count and training details of each method in each setting are given in \cref{app:details}.

\paragraph{Vertical carry.}
Only a looped model has a loop state.
Most looped diffusion models restart it at every denoising step \citep{lee2026loopmdm,carballo2026rmdm,fang2026alodlm}; \citet{cofre2026} instead reuse it across steps.
A vertical carry initializes the loop at step $k$ from the final loop state of step $k-1$,
\begin{equation}
h^{(0),k} = \alpha^k \odot h^{(S),k-1} + (1 - \alpha^k) \odot z^k,
\label{eq:vertical}
\end{equation}
where $z^k$ is the cold start and $\alpha^k \in [0,1]^L$ weights each position.
We examine two rules from \citet{cofre2026}.
\textbf{Full reuse} sets $\alpha^k = 1$, so the loop starts exactly where it ended at the previous step.
\textbf{Three-state reuse (3SR)} sets $\alpha^k$ per position: 1 for positions that were already visible, between 0.6 and 0.9 for positions that are still masked, and between 0 and 0.3 for positions revealed at step $k-1$, with both ranges increasing with the fraction of revealed tokens.
Both rules are applied at inference to models trained with cold starts, and they add no block passes.
\Cref{app:reuse} compares the two rules in both of our settings.

\paragraph{Combining the two.}
Since, in \cref{eq:injection}, the two carries act on different inputs of the loop, $e$ and $h^{(0)}$, they can be applied together without changing the model.
We study the combination in both of our settings (\cref{sec:results-genppl,sec:results-gsm8k}).

\section{Looped vs.\ Non-Looped Diffusion Models: A Controlled Comparison}
\label{sec:results-scale}

We first ask whether looping helps masked diffusion models when everything else is held fixed.
We train looped and non-looped models from scratch with the same parameters, data and number of tokens, and test them on likelihood and, in particular, on math and reasoning tasks, on which looping is known to help autoregressive models \citep{saunshi2025latent,kapl2026growing}.

\paragraph{Setup.}
We follow the same protocol as Parcae, which compares looped and non-looped autoregressive Transformers with the same parameters and training data, in a nanochat-based setup \citep{parcae2026,karpathy2025nanochat,feinashley2026attractor}.
For training, we use models with 370M ($n_p = n_r = n_c = 4$, $d = 1024$) and 1.3B ($n_p = n_r = n_c = 8$, $d = 1536$) parameters for 80 tokens per parameter (29.6B and 104.0B tokens), in packed sequences of 2048 tokens.
The data mixes 80\% FineWeb-Edu \citep{penedo2024fineweb} with 20\% Nemotron-CC-Math \citep{mahabadi2026nemotronccmath}; we include the math corpus explicitly to strengthen, and to be able to measure, math and reasoning abilities.
During training, the number of loop iterations is drawn for each sequence from a Poisson distribution with mean 8, and only the last four iterations receive gradients.
The initial loop state $h^{(0)}$ is a fresh truncated-normal draw at every forward pass.
For evaluation, we report the validation ELBO on a FineWeb-Edu validation split, scored on the same documents for every model, and few-shot accuracy on evaluation tasks from \citet{kapl2025do} and \citet{parcae2026}: six math word-problem tasks (MATH) and five reasoning primitives (PRIM; \citealp{saunshi2024inductive}), both 5-shot, and the CORE suite with its extended version at the suite's few-shot settings (\citealp{li2024datacomp}); looped models are evaluated at $S = 8$ (details in \cref{app:details}).
At 370M we train every model with three seeds and also compare against iso-compute baselines, both non-looped and looped (\cref{app:iso-compute}).

\begin{table}[t]
\caption{\textbf{The looped model is better on every metric at both sizes.}
Looped vs.\ non-looped masked diffusion language models trained from scratch at 80 tokens per parameter (29.6B tokens at 370M, 104B at 1.3B).
370M values are means over three training seeds (standard deviations in \cref{app:iso-compute}); 1.3B values are from one seed.
Validation ELBO is in nats per token ($\downarrow$) on the same 16.8M FineWeb-Edu tokens for every model.
Task scores are $\times 100$ ($\uparrow$): MATH averages six math word-problem tasks (exact match, 5-shot), PRIM five multiple-choice reasoning primitives (5-shot, chance level 16; per task in \cref{tab:prim-tasks}), and CORE and CORE Extended the centered accuracy on the 22 tasks of the CORE suite and on its 46-task extension, at the suite's few-shot settings.
Looped models are evaluated with $S{=}8$ loop iterations. Bold marks the best model at each size.}
\label{tab:pretraining}
\centering
\small
\setlength{\tabcolsep}{2.5pt}
\begin{tabular}{lrrrrr}
\toprule
Model & ELBO & MATH & PRIM & CORE & CORE Ext. \\
\midrule
\multicolumn{6}{l}{\textit{370M}} \\
Non-looped & 3.128 & 3.5 & 24.9 & 11.0 & 8.3 \\
Looped & \textbf{2.977} & \textbf{7.2} & \textbf{61.9} & \textbf{15.1} & \textbf{10.7} \\
\midrule
\multicolumn{6}{l}{\textit{1.3B}} \\
Non-looped & 2.835 & 15.5 & 54.4 & 17.9 & 13.0 \\
Looped & \textbf{2.699} & \textbf{21.2} & \textbf{67.6} & \textbf{24.1} & \textbf{19.3} \\
\bottomrule
\end{tabular}
\end{table}

\begin{table}[t]
\caption{\textbf{Looping greatly boosts performance on reasoning primitives.}
Reasoning primitives per task (accuracy $\times 100$, $\uparrow$; 5-shot multiple choice), the components of PRIM in \cref{tab:pretraining}, with the same models.
The two copying tasks use real words or random-letter words (chance level 10); the three variable-assignment tasks come in basic, code and math formats (chance level 20).
Bold marks the best model at each size.}
\label{tab:prim-tasks}
\centering
\small
\setlength{\tabcolsep}{3pt}
\ifdefined\vawidth\else\newlength{\vawidth}\fi
\settowidth{\vawidth}{Variable assignment}
\setlength{\vawidth}{\dimexpr(\vawidth-4\tabcolsep)/3\relax}
\begin{tabular}{lrrrrrr}
\toprule
& \multicolumn{2}{c}{Copying} & \multicolumn{3}{c}{Variable assignment} & \\
\cmidrule(lr){2-3} \cmidrule(lr){4-6}
Model & words & letters & \makebox[\vawidth][r]{basic} & \makebox[\vawidth][r]{code} & \makebox[\vawidth][r]{math} & PRIM \\
\midrule
\multicolumn{7}{l}{\textit{370M}} \\
Non-looped & 8.9 & 5.9 & 27.0 & 43.3 & 39.5 & 24.9 \\
Looped & \textbf{22.9} & \textbf{26.6} & \textbf{65.3} & \textbf{98.7} & \textbf{95.7} & \textbf{61.9} \\
\midrule
\multicolumn{7}{l}{\textit{1.3B}} \\
Non-looped & 21.5 & \textbf{23.8} & 42.3 & 96.8 & 87.5 & 54.4 \\
Looped & \textbf{23.2} & 19.3 & \textbf{96.4} & \textbf{99.8} & \textbf{99.2} & \textbf{67.6} \\
\bottomrule
\end{tabular}
\end{table}

With the same parameters and training tokens, the looped model is better than the non-looped one on every metric at both sizes (\cref{tab:pretraining}).
For example, at 370M, it is ahead on every metric for each of the three seeds, and its gains are largest on math and reasoning, where looping at least doubles accuracy.
The reasoning primitives show where looping helps (\cref{tab:prim-tasks}): at 370M, it lifts all three variable-assignment tasks, two of them to near-perfect accuracy, and at 1.3B, where the non-looped model already solves two of them, it closes the gap on the third.
The advantage of looping does not come from its extra compute alone: the looped model stays ahead of a non-looped model trained with the same compute on $3.3\times$ the tokens, and looped models that spend that compute on fewer loop iterations and more tokens perform about as well as it (\cref{app:iso-compute}).

\section{Horizontal and Vertical Carries}
\label{sec:results-carry}

We evaluate the carries of \cref{sec:method-carry} on generation,\footnote{Both carries act between consecutive denoising steps, so they play no role in likelihood-based evaluation: the ELBO and the multiple-choice tasks of \cref{sec:results-scale}, which are scored with Monte Carlo estimates of the ELBO, evaluate each noised input on its own.} in two settings: unconditional generation at 170M (\cref{sec:results-genppl}) and mathematical reasoning at 1.3B (\cref{sec:results-gsm8k}).
The two settings differ in scale, data, training budget and evaluation, so we compare methods only within a setting.
In each setting, we ask whether horizontal carries improve the looped model, whether the vertical carry lets it loop less without sacrificing performance, and whether the two carries combine.

\subsection{Unconditional Generation}
\label{sec:results-genppl}

\paragraph{Setup.}
At 170M we use the OpenWebText setting of MDLM \citep{sahoo2024mdlm}, a standard benchmark for masked diffusion language models in which unconditional samples are scored by their generative perplexity under GPT-2 Large (\citealp{lou2024sedd,jo2025loopholing}; \mbox{\citealp{softmasked2025}}).
The looped model ($n_p = n_r = n_c = 4$, $d = 768$, loop started from zeros) is trained from scratch for 300K steps (157B tokens), which makes it iso-compute with a 1M-step MDLM (\cref{app:owt-base}).
Each horizontal carry is added by 50K steps of continued training (26.2B tokens; 6.2K steps for SCMDM); \cref{app:nonlooped} shows the carries on the non-looped model and explains these training lengths.
As vertical carry we use 3SR.
We draw 512 unconditional samples of 1024 tokens with the ancestral sampler, which unmasks tokens at random positions.
Sampling has two budgets, the number of denoising iterations $T$ and the number of loop iterations $S$ in each of them.
To keep the number of runs manageable, we vary only $T$, the standard budget of masked diffusion models, from 8 to 1024, and fix $S{=}8$, the mean of the training distribution; with the vertical carry, we test whether the model can loop less at $S{=}2$.

\paragraph{Entropy-matched generative perplexity.}
Generative perplexity can be lowered by making samples less diverse, so comparing models at different sample entropies can be misleading \citep{acquaviva2026flowevals}.
We therefore compare all models at the entropy of real OpenWebText text, $H^\star = 5.45$ nats: for every model and number of steps, we vary the nucleus-sampling threshold and read off the generative perplexity at $H^\star$ (details in \cref{app:details-genppl}).
All generative perplexities in this paper are entropy-matched in this way.

\begin{table*}[t]
\caption{\textbf{Horizontal carries improve over the looped model without carry, and the vertical carry improves them further.}
Entropy-matched generative perplexity ($\downarrow$) of 170M looped MDLMs on OpenWebText.
Columns give the number of denoising iterations $T$ for 1024-token sequences.
\emph{Left:} $S{=}8$ loop iterations without loop-state reuse (40 block passes per iteration).
\emph{Right:} the same checkpoints sampled at $S{=}2$ with 3SR loop-state reuse, applied at inference without retraining (16 block passes per iteration).
Bold marks the best value per column within each side.
Small numbers, where a model improves: \emph{left,} in blue, the share (\%) of the gap between the looped model without carry (first row) and real OpenWebText text (generative perplexity 14.8) that a horizontal carry closes; \emph{right,} in green, the further share (\%) of the same gap that the vertical carry closes for the same model and $T$, so that blue and green add up to the share closed by both carries.}
\label{tab:genppl-looped}
\centering
\footnotesize
\setlength{\tabcolsep}{3pt}
\begin{tabular}{l*{8}{r}@{\hspace{12pt}}*{8}{r}}
\toprule
& \multicolumn{8}{c}{$S{=}8$, no reuse} & \multicolumn{8}{c}{$S{=}2$, 3SR reuse} \\
\cmidrule(lr){2-9} \cmidrule(lr){10-17}
Denoising iterations $T$ & 8 & 16 & 32 & 64 & 128 & 256 & 512 & 1024 & 8 & 16 & 32 & 64 & 128 & 256 & 512 & 1024 \\
\midrule
Looped (no carry) & \textbf{185.9} & \textbf{86.2} & 58.9 & 52.1 & 49.9 & 49.2 & 49.9 & 49.3 & 292.6 & 124.0 & 70.2 & 52.4 & 46.8 & 43.6 & 42.5 & 42.4 \\[-2.5pt]
&  &  &  &  &  &  &  &  &  &  &  &  & {\scriptsize\color{pctreuse}9} & {\scriptsize\color{pctreuse}16} & {\scriptsize\color{pctreuse}21} & {\scriptsize\color{pctreuse}20} \\[1pt]
+ Loopholing & 287.7 & 117.9 & 69.5 & 55.2 & 50.0 & 47.5 & 46.8 & 45.2 & 371.8 & 169.8 & 87.7 & 57.6 & 47.0 & 42.0 & 39.5 & 39.3 \\[-2.5pt]
&  &  &  &  &  & {\scriptsize\color{pctbetter}5} & {\scriptsize\color{pctbetter}9} & {\scriptsize\color{pctbetter}12} &  &  &  &  & {\scriptsize\color{pctreuse}9} & {\scriptsize\color{pctreuse}16} & {\scriptsize\color{pctreuse}20} & {\scriptsize\color{pctreuse}17} \\[1pt]
+ Soft-Masked & 238.3 & 103.9 & 62.3 & 50.6 & 45.5 & 43.1 & 42.1 & 41.2 & 309.4 & 140.7 & 77.9 & 52.4 & 43.1 & 39.5 & \textbf{35.5} & \textbf{34.1} \\[-2.5pt]
&  &  &  & {\scriptsize\color{pctbetter}4} & {\scriptsize\color{pctbetter}13} & {\scriptsize\color{pctbetter}18} & {\scriptsize\color{pctbetter}22} & {\scriptsize\color{pctbetter}24} &  &  &  &  & {\scriptsize\color{pctreuse}6} & {\scriptsize\color{pctreuse}10} & {\scriptsize\color{pctreuse}19} & {\scriptsize\color{pctreuse}20} \\[1pt]
+ RCD & 401.7 & 225.5 & 116.9 & 76.5 & 61.0 & 52.9 & 51.2 & 49.6 & 449.2 & 271.1 & 144.4 & 82.9 & 59.0 & 47.0 & 43.5 & 39.9 \\[-2.5pt]
&  &  &  &  &  &  &  &  &  &  &  &  & {\scriptsize\color{pctreuse}6} & {\scriptsize\color{pctreuse}17} & {\scriptsize\color{pctreuse}22} & {\scriptsize\color{pctreuse}28} \\[1pt]
+ Relay & 198.8 & 87.7 & \textbf{58.8} & 49.6 & 46.8 & 46.4 & 46.0 & 46.4 & \textbf{278.7} & \textbf{123.1} & \textbf{69.9} & 51.4 & 45.5 & 40.8 & 40.1 & 38.3 \\[-2.5pt]
&  &  &  & {\scriptsize\color{pctbetter}7} & {\scriptsize\color{pctbetter}9} & {\scriptsize\color{pctbetter}8} & {\scriptsize\color{pctbetter}11} & {\scriptsize\color{pctbetter}9} &  &  &  &  & {\scriptsize\color{pctreuse}4} & {\scriptsize\color{pctreuse}16} & {\scriptsize\color{pctreuse}17} & {\scriptsize\color{pctreuse}23} \\[1pt]
+ SCMDM & 262.0 & 102.2 & 59.8 & \textbf{47.1} & \textbf{43.6} & \textbf{41.7} & \textbf{41.7} & \textbf{40.8} & 406.4 & 166.5 & 76.1 & \textbf{50.3} & \textbf{42.4} & \textbf{38.3} & 36.8 & 35.4 \\[-2.5pt]
&  &  &  & {\scriptsize\color{pctbetter}13} & {\scriptsize\color{pctbetter}18} & {\scriptsize\color{pctbetter}22} & {\scriptsize\color{pctbetter}23} & {\scriptsize\color{pctbetter}25} &  &  &  &  & {\scriptsize\color{pctreuse}3} & {\scriptsize\color{pctreuse}10} & {\scriptsize\color{pctreuse}14} & {\scriptsize\color{pctreuse}15} \\[1pt]
\bottomrule
\end{tabular}
\end{table*}

\begin{figure*}[t]
\centering
\includegraphics[width=\textwidth]{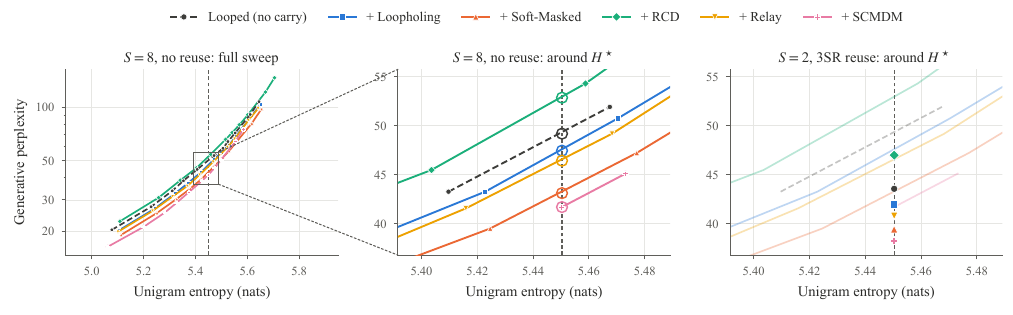}
\caption{\textbf{At matched entropy, horizontal carries lower the generative perplexity of the looped model, and the vertical carry lowers it further.}
Generative perplexity against unigram entropy of 170M looped models with $T{=}256$ denoising iterations; each curve joins sampling runs of one model at different nucleus (top-$p$) thresholds, which trade entropy for perplexity, and the dashed line marks $H^\star$, the entropy of real OpenWebText text.
\emph{Left and middle:} $S{=}8$ without loop-state reuse, as a full sweep (log scale) and around $H^\star$; rings mark the values read off at $H^\star$ (\cref{tab:genppl-looped}, left).
\emph{Right:} the same checkpoints at $S{=}2$ with 3SR reuse, with markers at $H^\star$ (\cref{tab:genppl-looped}, right) and the curves of the middle panel in light lines.
All sampling budgets are in \cref{fig:genppl-looped-grid,fig:genppl-3sr-grid}.}
\label{fig:genppl-main}
\end{figure*}

\paragraph{Horizontal carry.}
With at least 128 denoising iterations, every horizontal carry except RCD matches or improves on the looped model without carry, and SCMDM and Soft-Masked close the largest share of the gap to real OpenWebText text (\cref{tab:genppl-looped}, left, blue; \cref{fig:genppl-main} shows $T{=}256$).
With 16 or fewer iterations, however, where many tokens are unmasked at once and the carry is less reliable, every carry is worse than none: horizontal carries improve quality where it is already high, but they do not make sampling with few iterations work.
This agrees with the original papers, which report their gains with many iterations; where Loopholing and RCD unmask many tokens per iteration, their gains also shrink or reverse \citep{jo2025loopholing,rcd2026}.
Large budgets are also where comparing generative perplexities is meaningful, since with few iterations generative perplexity is high for every model.

\paragraph{Vertical carry.}
The vertical carry lets the model loop less.
With at least 128 denoising iterations, the looped model with 3SR at $S{=}2$ improves on the model at $S{=}8$ without it, with less than half the block passes per step (16 against 40; \cref{tab:genppl-looped}, right, first row, green).
\Cref{tab:tail} gives a geometric picture of the vertical carry: the carried state starts the loop much closer to where it settles.
We run the loop for 48 iterations at one denoising step, from a cold start and from the carried state (here with full reuse), and measure how much the loop state still moves after each iteration.
Before any iteration, the loop started from the carried state moves far less than from a cold start, and a cold loop needs many iterations to move as little (\cref{tab:tail}).
In \cref{app:teacher-forced}, we examine a teacher-forced likelihood that involves no sampling, on which the vertical carry also lets the model loop less.

\begin{table}[!tb]
\caption{\textbf{From the carried state, the loop starts much closer to where it settles than from a cold start.}
The carried state at $i{=}0$ is about as settled as a cold start at $i{=}20$ (shaded).
Rows: number of loop iterations $i$ already applied, out of 48, at one denoising step.
Columns: the loop started cold (the training initialization) or from the carried state (full reuse).
Entries: how far the loop state still moves, i.e., its largest L2 distance to any later loop state, averaged over positions (small, blue: divided at each position by that position's norm in the cold run's $h^{(47)}$, in \%); absolute distances depend on each model's width and are not comparable across the two models.
Protocol in \cref{app:details-tail}.}
\label{tab:tail}
\centering
\small
\setlength{\tabcolsep}{3pt}
\begin{tabular}{r r@{\,}B r@{\,}B r@{\,}B r@{\,}B}
\toprule
& \multicolumn{4}{c}{170M, OpenWebText} & \multicolumn{4}{c}{1.3B, after the anneal} \\
\cmidrule(lr){2-5} \cmidrule(lr){6-9}
Iteration $i$ & \multicolumn{2}{c}{cold} & \multicolumn{2}{c}{carried} & \multicolumn{2}{c}{cold} & \multicolumn{2}{c}{carried} \\
\midrule
0 & 213 & 100 & \multicolumn{1}{>{\columncolor{tailshade}[\tabcolsep][1.7pt]}r@{\,}}{3.63} & \multicolumn{1}{@{}>{\columncolor{tailshade}[0pt][\tabcolsep]\scriptsize\color{pctbetter}}l}{1.61} & 254 & 100 & \multicolumn{1}{>{\columncolor{tailshade}[\tabcolsep][1.7pt]}r@{\,}}{2.12} & \multicolumn{1}{@{}>{\columncolor{tailshade}[0pt][\tabcolsep]\scriptsize\color{pctbetter}}l}{0.85} \\
1 & 90.2 & 42.3 & 3.09 & 1.40 & 139 & 57.1 & 1.82 & 0.74 \\
2 & 59.4 & 27.9 & 2.66 & 1.22 & 79.1 & 31.5 & 1.68 & 0.70 \\
4 & 29.7 & 14.0 & 1.99 & 0.92 & 28.9 & 10.1 & 1.41 & 0.60 \\
8 & 11.3 & 5.35 & 1.15 & 0.54 & 9.10 & 3.18 & 1.09 & 0.48 \\
16 & 4.50 & 2.11 & 0.51 & 0.24 & 2.75 & 1.14 & 0.78 & 0.35 \\
20 & \multicolumn{1}{>{\columncolor{tailshade}[\tabcolsep][1.7pt]}r@{\,}}{3.29} & \multicolumn{1}{@{}>{\columncolor{tailshade}[0pt][\tabcolsep]\scriptsize\color{pctbetter}}l}{1.54} & 0.40 & 0.19 & \multicolumn{1}{>{\columncolor{tailshade}[\tabcolsep][1.7pt]}r@{\,}}{2.03} & \multicolumn{1}{@{}>{\columncolor{tailshade}[0pt][\tabcolsep]\scriptsize\color{pctbetter}}l}{0.88} & 0.67 & 0.30 \\
32 & 1.34 & 0.62 & 0.22 & 0.10 & 0.97 & 0.43 & 0.50 & 0.23 \\
46 & 0.11 & 0.05 & 0.07 & 0.03 & 0.33 & 0.15 & 0.30 & 0.13 \\
\bottomrule
\end{tabular}

\end{table}

\paragraph{Both carries.}
The vertical carry improves each of the five horizontal carries: with at least 128 denoising iterations, 3SR at $S{=}2$ lowers the generative perplexity of every model with a horizontal carry below its value at $S{=}8$ without it, closing a further 3 to 28\% of the gap to real OpenWebText text (\cref{tab:genppl-looped}, right, green, and, at $T{=}256$, \cref{fig:genppl-main}, right).
The horizontal carries also keep their advantage when 3SR lets the model loop less: with 3SR at $S{=}2$, those that improve on the looped model without carry at $S{=}8$ also improve on 3SR alone (\cref{tab:genppl-looped}, right).
The two carries together thus give the best quality at a lower cost per step: at $T{=}1024$, Soft-Masked and SCMDM with 3SR at $S{=}2$ reach the lowest generative perplexities in \cref{tab:genppl-looped} with 16 instead of 40 block passes per step, and close 44\% and 40\% of the gap to real OpenWebText text, the sums of their blue and green numbers.

\begin{figure*}[t]
\centering
\includegraphics[width=\textwidth]{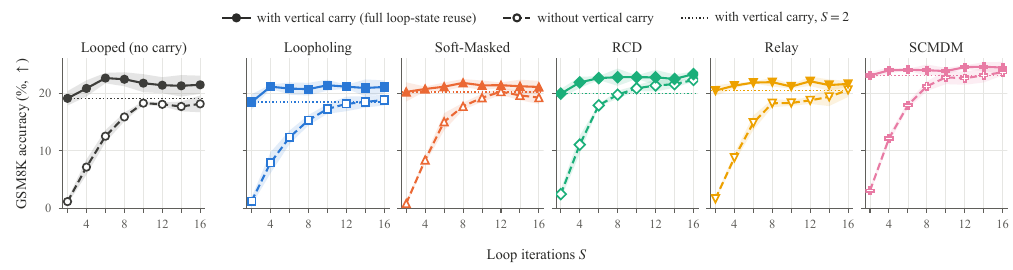}
\caption{\textbf{With the vertical carry, two loop iterations are as accurate as looping to saturation without it;} this holds for all models but RCD.
GSM8K accuracy (\%, $\uparrow$; as in \cref{tab:gsm8k}) of 1.3B looped models after math annealing against the number of loop iterations $S$ per denoising iteration, without vertical carry (dashed lines, open markers) and with full loop-state reuse (solid lines, filled markers); the dotted line marks each model's accuracy with the vertical carry at $S{=}2$.
Lines join means over three seeds of the anneal, and bands show one standard deviation.}
\label{fig:gsm8k-per-model}
\end{figure*}

\begin{figure*}[t]
\centering
\includegraphics[width=\textwidth]{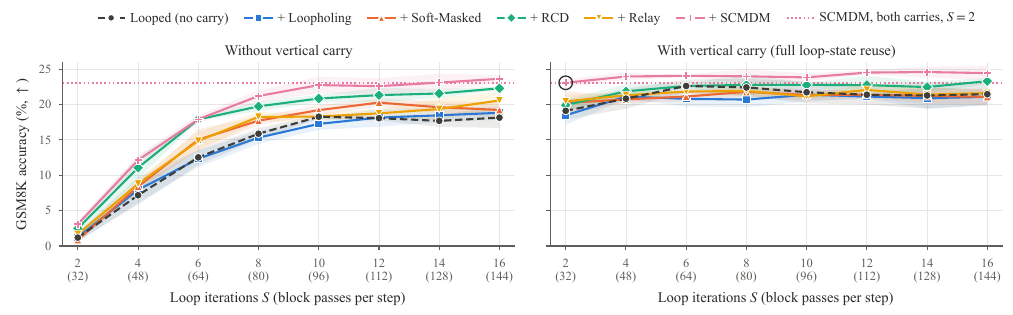}
\caption{\textbf{Horizontal carries improve the looped model; the most accurate model combines them with the vertical carry.}
GSM8K accuracy (\%, $\uparrow$) of the models of \cref{fig:gsm8k-per-model} against the number of loop iterations $S$, with block passes per denoising iteration ($8 + 8S + 8$) in parentheses, without the vertical carry (left) and with it (right); means and bands as in \cref{fig:gsm8k-per-model}.
The dotted line marks SCMDM with both carries at $S{=}2$ (circled): with just 32 block passes, it is on par with or more accurate than every other model in any setting.}
\label{fig:gsm8k-depth}
\end{figure*}

\subsection{Mathematical Reasoning}
\label{sec:results-gsm8k}

\paragraph{Setup.}
At 1.3B we replace the last 5{,}851 steps (3.07B tokens) of pretraining by an annealing phase on a mixture of the pretraining data and OpenMathInstruct-2 \citep{toshniwal2024openmathinstruct2}, similarly to RCD \citep{rcd2026}, with about half of the tokens from each; we run it without carry and with each horizontal carry, with three seeds each, all branching from the same checkpoint.
As vertical carry we use full reuse.
We evaluate GSM8K \citep{cobbe2021gsm8k} with 8-shot chain-of-thought prompts and strict answer matching on all 1{,}319 problems, with a generation window of 256 tokens and one token decoded per denoising step: at each step, we greedily unmask the masked position with the highest predicted probability.
We thus fix the number of denoising steps and vary the number of loop iterations from $S{=}2$ to 16.
We report means over the three seeds and test differences with a two-sided $t$-test over the per-seed differences; \cref{tab:gsm8k} gives standard deviations and tests.
Before the anneal, the looped model scores 6.1\% at $S{=}8$ without loop-state reuse, against 15.9\% after it (\cref{tab:gsm8k}).

\paragraph{Horizontal carry.}
Without the vertical carry, every horizontal carry is on par with or more accurate than the looped model without carry at every number of loop iterations (\cref{fig:gsm8k-depth}, left).
Loopholing matches it, and the other four are more accurate, RCD and SCMDM significantly so at almost every number of loop iterations.
With one token unmasked per denoising step, this is the regime of many denoising iterations, in which horizontal carries also improve unconditional generation (\cref{sec:results-genppl}).
The conventions each carry is evaluated with are listed in \cref{app:details}.

\paragraph{Vertical carry.}
The vertical carry makes every model more accurate at every number of loop iterations we test (\cref{fig:gsm8k-per-model}).
In fact, more holds: with just two loop iterations, every model except RCD is as accurate as when it loops to saturation without the vertical carry.
As at 170M, the carried state starts the loop much closer to where it settles (\cref{tab:tail}, right).
Controls for the gain from the vertical carry are in \cref{app:reuse-controls}.

\paragraph{Both carries.}
The vertical carry boosts the looped model without horizontal carry, but that model still lags clearly behind the most accurate one, which combines the vertical carry with SCMDM (\cref{fig:gsm8k-depth}, right).
Even when compute matters most, it is still the model to use: at $S{=}2$, with just 32 block passes per step, it is on par with or more accurate than every other model in any setting.

\section{Conclusion}
\label{sec:conclusion}

We studied carries, which let looped diffusion language models pass on what they compute along both axes of iteration from one denoising step to the next.
In a controlled comparison of models trained from scratch at up to 1.3B parameters, looping improves likelihood and downstream accuracy, especially in math and reasoning.
Horizontal carries help when denoising iterations are many, the vertical carry lets the model loop less, and with both, the looped model reaches its best samples and answers with fewer block passes per step.
Our study has limitations: the 1.3B models are pretrained once, our two settings differ in scale, data and evaluation, and at 170M we test only two numbers of loop iterations.
Training looped models with carries from the start, and with fewer loop iterations, are natural next steps.

\clearpage
\makeatletter\global\@colht\textheight\global\@colroom\textheight\global\vsize\textheight\makeatother
\raggedbottom %
\section*{Impact Statement}

This paper presents work whose goal is to advance the field of Machine
Learning. There are many potential societal consequences of our work, none
which we feel must be specifically highlighted here.

\bibliography{example_paper}
\bibliographystyle{icml2026}

\newpage
\appendix
\onecolumn

\section{Experimental Details}
\label{app:details}

This appendix gives the architectures, training recipes and evaluation protocols behind \cref{sec:results-scale,sec:results-carry}.
We use three settings: pretraining from scratch at 370M and 1.3B parameters (\cref{sec:results-scale}), unconditional generation on OpenWebText at 170M parameters (\cref{sec:results-genppl}), and a math anneal of the 1.3B looped model (\cref{sec:results-gsm8k}).
\Cref{tab:hyperparams} summarizes the looped models and their training, and \cref{tab:carries} the horizontal carries.

\subsection{Architectures}
\label{app:details-arch}

\paragraph{Shared design.}
All looped models follow \cref{sec:method-ldlm}: a prelude of $n_p$ blocks, a core of $n_r$ blocks applied $S$ times with the injection of \cref{eq:injection} at every iteration, a linear readout of $h^{(S)}$, and a coda of $n_c$ blocks followed by the output layer.
The decay $\bar A$ and the step size $\Delta$ act per channel, and $B$ is a full matrix.
Only $h^{(S)}$ reaches the coda; intermediate loop states are discarded.
Attention is bidirectional, and neither the blocks nor the injection receive the diffusion time or the index of the loop iteration.
The non-looped baseline of each size applies the same $n_p + n_r + n_c$ distinct blocks once, without injection and readout.

\paragraph{370M and 1.3B.}
The blocks follow Parcae \citep{parcae2026}, with RMSNorm ($\epsilon = 10^{-5}$), QK-normalization, a ReLU$^2$ MLP of width $4d$, rotary position embeddings with base 50{,}000, no biases, and tied input and output embeddings.
Every second block, always including the last, also has a value embedding: a separate embedding table over the vocabulary whose output $\nu$ is added to the attention values as $v + g \odot \nu$, where the gate $g = 2\,\sigma(W_g\, x_{1:32}) \in (0, 2)$ is a linear map of the first 32 channels of the block input, with one value per token and key-value head.
This gives 6 of the 12 distinct blocks at 370M and 12 of the 24 at 1.3B; the value embeddings of the core blocks act at every loop iteration, and the non-looped baselines have them too.
The tokenizer is a byte-level BPE with 32{,}768 entries: three special tokens, the 256 single bytes and 32{,}509 learned merges.
It is trained with the HuggingFace \texttt{tokenizers} library and a GPT-4-style pre-tokenization pattern that splits runs of digits into groups of at most two.
We add \texttt{[MASK]} as one more row of the embedding matrix, which the tokenizer never produces, and pad the matrix to 32{,}832 rows, a multiple of 64.
The prelude output is normalized before it is injected, $B$ is initialized to the identity, and the injection parameters receive no weight decay.
The initial loop state $h^{(0)}$ is drawn anew at every forward pass, in training and at inference, from a normal distribution with mean 0 and standard deviation $\sqrt{2/(5d)}$ (0.016 at 1.3B), truncated at $\pm 3$ standard deviations.

\paragraph{170M.}
The blocks are the DiT blocks of MDLM \citep{sahoo2024mdlm}, with LayerNorm, a GELU (tanh) MLP of width $4d$, dropout 0.1, rotary position embeddings with base 10{,}000, and untied input and output embeddings over the GPT-2 vocabulary of 50{,}257 tokens plus \texttt{[MASK]}.
Their adaLN-zero modulation receives a learned constant, since the network is not conditioned on time, as in the released MDLM OpenWebText model.
The prelude output $e$ is injected without normalization, $B$ is a dense $768 \times 768$ matrix with Kaiming-uniform initialization, and the vectors $a$ and $\delta$ of \cref{eq:injection} start at zero.
The readout is a $768 \times 768$ linear map.
The loop starts from $h^{(0)} = 0$ at every forward pass, in training and at inference without loop-state reuse.

\begin{table}[t]
\caption{Looped models and their training in our three settings.
The non-looped baselines use the same blocks applied once and the same training.
Where the 370M and 1.3B models agree, one entry spans both columns.}
\label{tab:hyperparams}
\centering
\small
\begin{tabular}{@{}p{4.3cm}p{4.3cm}p{3.0cm}p{3.0cm}@{}}
\toprule
& 170M & 370M & 1.3B \\
\midrule
\multicolumn{4}{@{}l}{\textit{Model}} \\
Blocks $n_p / n_r / n_c$ & 4 / 4 / 4 & 4 / 4 / 4 & 8 / 8 / 8 \\
Width $d$ / attention heads & 768 / 12 & 1024 / 8 & 1536 / 12 \\
Parameters, looped & 170{,}808{,}402 & 388{,}462{,}080 & 1{,}339{,}869{,}696 \\
Parameters, non-looped & 169{,}627{,}218 & 386{,}361{,}856 & 1{,}335{,}146{,}496 \\
Block passes per step, $S{=}8$ (non-looped) & 40 (12) & 40 (12) & 80 (24) \\
Normalization & LayerNorm & \multicolumn{2}{p{6.4cm}}{RMSNorm, QK-norm} \\
MLP & GELU (tanh), width $4d$ & \multicolumn{2}{p{6.4cm}}{ReLU$^2$, width $4d$} \\
Rotary base & 10{,}000 & \multicolumn{2}{p{6.4cm}}{50{,}000} \\
Input and output embeddings & untied & \multicolumn{2}{p{6.4cm}}{tied} \\
Vocabulary & 50{,}257 + \texttt{[MASK]} & \multicolumn{2}{p{6.4cm}}{32{,}768 + \texttt{[MASK]}} \\
Sequence length & 1024 & \multicolumn{2}{p{6.4cm}}{2048} \\
Initial loop state $h^{(0)}$ & zeros & \multicolumn{2}{p{6.4cm}}{truncated normal, std $\sqrt{2/(5d)}$, new draw per forward pass} \\
\midrule
\multicolumn{4}{@{}l}{\textit{Training}} \\
Data & OpenWebText & \multicolumn{2}{p{6.4cm}}{80\% FineWeb-Edu, 20\% Nemotron-CC-Math} \\
Loop count $S$ & Poisson(8) clamped to $[1, 24]$, one draw per step & \multicolumn{2}{p{6.4cm}}{$\max(1, \mathrm{Poisson}(8))$, one draw per sequence} \\
Iterations with gradient & last $\min(S, 5)$ & \multicolumn{2}{p{6.4cm}}{last $\min(S, 4)$} \\
Optimizer & AdamW & \multicolumn{2}{p{6.4cm}}{Muon and AdamW} \\
Peak learning rate & $3 \times 10^{-4}$ & 0.008 (Muon), 0.008 (AdamW) & 0.008 (Muon), 0.006 (AdamW) \\ %
AdamW $\beta_1$, $\beta_2$, $\epsilon$ & 0.9, 0.999, $10^{-8}$ & \multicolumn{2}{p{6.4cm}}{0.8, 0.95, $10^{-10}$} \\ %
Schedule & linear warm-up over 2{,}500 steps, then constant & \multicolumn{2}{p{6.4cm}}{no learning-rate warm-up; constant, then linear decay to 0 over the second half} \\
Weight decay & 0 & \multicolumn{2}{p{6.4cm}}{0.2 (Muon), decayed linearly to 0; 0 (AdamW)} \\
Gradient clipping & 1.0 & \multicolumn{2}{p{6.4cm}}{1.0} \\
Batch (sequences $\times$ length) & $512 \times 1024$ & \multicolumn{2}{p{6.4cm}}{$256 \times 2048$} \\
Steps & 300{,}000 & 56{,}456 & 198{,}363 \\
Tokens & 157.3B & 29.6B & 104.0B \\
EMA decay & 0.9999 & \multicolumn{2}{p{6.4cm}}{none} \\ %
Training runs & 1 & 3 & 1 \\
\bottomrule
\end{tabular}
\end{table}

\subsection{Training Objective and Loop Count}
\label{app:details-objective}

\paragraph{Objective.}
At 370M and 1.3B, we use the absorbing-state masked diffusion loss: for each sequence, we draw $t \sim \mathcal{U}(0, 1)$ and mask each position independently with probability $p_{\text{mask}} = (1 - \varepsilon)\, t + \varepsilon$, with $\varepsilon = 10^{-3}$.
The loss is the cross-entropy at masked positions weighted by $1/p_{\text{mask}}$, summed and divided by the number of all positions, which gives a per-token estimate of the negative ELBO.
At 170M, we use the continuous-time negative ELBO of MDLM with its SUBS parameterization, a log-linear noise schedule and antithetic sampling of $t$, as in the released MDLM.
In both settings, the loss is computed once, on the output of the coda.

\paragraph{Loop count at 370M and 1.3B.}
For every sequence in a batch, we draw $S = \max(1, N)$ with $N \sim \mathrm{Poisson}(8)$ and no upper bound, so that $\mathbb{E}[S] = 8$.
The first $S - k$ iterations run without gradient, and only the last $k = \min(S, 4)$ iterations receive gradients (truncated backpropagation through the loop).
The iso-compute looped models of \cref{app:iso-compute} use the same scheme with $N \sim \mathrm{Poisson}(4)$ and $k = \min(S, b)$, $b \in \{2, 4\}$.

\paragraph{Loop count at 170M.}
We draw one $S \sim \mathrm{Poisson}(8)$, clamped to $[1, 24]$, per optimizer step and use it for the whole batch.
Before core iteration $s$ ($s = 0, \dots, S - 1$), the loop state is detached if $s < S - 4$.
Hence the last $\min(S, 5)$ core iterations receive gradients, with backpropagation through at most four state transitions, and through the whole loop when $S \le 5$.
The same $S$ is used for every forward pass of an update, including the extra passes of the carry methods (\cref{app:details-carries}).

At evaluation, $S$ is fixed in both settings.

\subsection{Pretraining at 370M and 1.3B}
\label{app:details-pretrain}

We train on packed sequences of 2048 tokens from a mixture of 80\% FineWeb-Edu and 20\% Nemotron-CC-Math (its 4+ subset) \citep{mahabadi2026nemotronccmath}.
We optimize with Muon and AdamW, with the same settings for looped and non-looped models.
The peak learning rate of the Muon parameters is 0.008 at both sizes, and that of the AdamW parameters is 0.008 at 370M and 0.006 at 1.3B.
Muon multiplies the learning rate of each matrix by $\max(1, d_{\mathrm{out}}/d_{\mathrm{in}})^{1/2}$, so that the input matrix of each MLP ($4d \times d$) trains at twice the peak rate.
Muon uses Nesterov momentum, which increases from 0.85 to 0.95 over the first 300 steps.
Muon trains the weight matrices of the attention and MLP layers, and AdamW, with $\beta_1 = 0.8$, $\beta_2 = 0.95$ and $\epsilon = 10^{-10}$, trains all other parameters: the embedding tables, the normalization gains, and $a$, $\delta$, $B$ and the readout of the looped models.
The learning rate follows a trapezoidal schedule without warm-up: it stays at its peak for the first half of training and decays linearly to zero over the second half.
The Muon parameters use weight decay 0.2, decayed linearly to zero, and the AdamW parameters use none.
We keep no moving average of the weights and clip gradients at a global norm of 1.0.
Each step processes 256 sequences, that is, 524{,}288 tokens.
Training lasts 56{,}456 steps at 370M and 198{,}363 steps at 1.3B, or 80 tokens per parameter (29.6B and 104.0B tokens), and the looped and non-looped models of each size are trained on the same data for the same number of steps.
At 370M, every model is trained with three seeds; at 1.3B, with one.

\subsection{OpenWebText Setting at 170M}
\label{app:details-owt}

\paragraph{Base model.}
We train the looped model from scratch on OpenWebText for 300{,}000 steps of 512 sequences of 1024 tokens, that is, 524{,}288 tokens per step, 157.3B tokens in total and about 17.6 passes over the training set.
We use AdamW ($\beta_1 = 0.9$, $\beta_2 = 0.999$, $\epsilon = 10^{-8}$, no weight decay) with a learning rate of $3 \times 10^{-4}$, reached by a linear warm-up over 2{,}500 steps and constant afterwards, and clip gradients at norm 1.0.
We keep an exponential moving average (EMA) of the weights with decay 0.9999 and evaluate the EMA weights at step 300{,}000.
Training uses bf16 mixed precision, with LayerNorm and rotary embeddings in fp32.
The mean loop count during training is 8, so a training step costs 40 forward block passes per token on average, and 300{,}000 steps match 1M steps of the 12-block MDLM in forward block passes.
Since only the last $\min(S, 5)$ core iterations receive gradients, the looped model performs on average 27.4 backward block passes per token, so over training it performs 68\% of the backward block passes of a 1M-step MDLM, which has one backward pass for each forward one.
As the non-looped reference, we use the released MDLM OpenWebText checkpoint (1.11M steps), which has the same width, 12 blocks and the same objective.

\paragraph{Continued training with horizontal carries.}
Each horizontal carry is added to the EMA weights of the looped model at step 300{,}000 by 50{,}000 steps of continued training (26.2B tokens).
Only the parameters that a method adds start fresh; all blocks, the injection and the readout start from the trained model.
We use a new AdamW state with the hyperparameters above, a new linear warm-up over 2{,}500 steps to a constant learning rate of $3 \times 10^{-4}$, dropout 0.1, and the loop-count distribution and truncated backpropagation of the base model.
The EMA uses the warm-up of MDLM, with decay $\min(0.9999, (1 + n)/(10 + n))$ after $n$ updates, restarted at $n = 0$.
For SCMDM, we report the checkpoint after 6{,}199 steps of the same run (3.25B tokens), the post-training budget of \citet{scmdm2026} (\cref{app:nonlooped}).
The carries are computed in fp32.

\paragraph{Carries on the non-looped model.}
The non-looped carry models of \cref{app:nonlooped} use the same recipe, starting from the non-EMA weights of the released MDLM checkpoint.
For Soft-Masked, we evaluate the checkpoint released by its authors, which continues the released MDLM checkpoint for 50{,}000 steps.
The non-looped SCMDM model starts from the released EMA weights and is trained for 6{,}199 steps with a warm-up over 200 steps and a fixed EMA decay of 0.999.

\subsection{Math Anneal at 1.3B}
\label{app:details-anneal}

We branch from step 192{,}512 of the 1.3B looped pretraining run and replace its last 5{,}851 steps, up to step 198{,}363 (3.07B tokens), by an anneal on a mixture of the pretraining data and OpenMathInstruct-2 \citep{toshniwal2024openmathinstruct2}.
The mixture contains five pretraining documents for every three OpenMathInstruct-2 documents, so that approximately 50\% of the tokens come from OpenMathInstruct-2.
The anneal keeps the optimizer settings of pretraining, without learning-rate warm-up: the learning rate resumes the linear cool-down at $3.54 \times 10^{-4}$ for the AdamW parameters (peak 0.006) and decays to zero at the end of the anneal, and the Muon parameters use weight decay 0.2.
Each step processes 524{,}288 tokens in sequences of 2048 tokens.
Every model in \cref{tab:gsm8k} is trained with this recipe with three seeds, from the same checkpoint.
With a horizontal carry, the main pass draws $S$ as in pretraining, and the pass that produces the carry runs with $S = 4$.

\subsection{Horizontal Carries}
\label{app:details-carries}

\paragraph{Common to all methods.}
Every horizontal carry changes the token embedding before the prelude, or before the first block in non-looped models.
The initial loop state is unchanged, so the carry reaches the core only through $e$, which is injected at every iteration.
At inference, each denoising step runs a single forward pass, as without carry, and the carry for the next step is taken from that pass; this also holds for RCD, which uses a frozen reference model only in training.
In training, each update first runs a pass that produces the carry and then the pass on which the loss is computed, so it runs one extra forward pass (at 170M, on about 80\% of updates for Soft-Masked and RCD).
\Cref{tab:carries} lists, for each method, the carried quantity, the positions it changes, its source in training, its input at the first denoising step, and the number of added parameters.

\begin{table}[t]
\caption{Horizontal carries in our two settings.
All of them change the token embedding before the prelude.
The step-0 input is the null carry used at the first denoising step, where ``none'' leaves the embedding unchanged.
The last two columns give the number of added parameters.}
\label{tab:carries}
\centering
\small
\begin{tabular}{@{}lllp{3.0cm}p{3.4cm}rr@{}}
\toprule
Method & Carried & Positions & Source in training & Step-0 input & 170M & 1.3B \\
\midrule
Loopholing & $\bar h^{k-1}$ & all & first pass, detached & zero vector through LN & 1{,}536 & 3{,}072 \\
Relay & $\bar h^{k-1}$ & all & first pass, with gradient & zero vector through LN (170M); none (1.3B) & 1{,}536 & 3{,}072 \\
RCD & $p^{k-1}$ & masked & frozen reference model & none & 0 & 0 \\
Soft-Masked & top-3 of $p^{k-1}$ & masked & first pass, detached & none & 3 & 3 \\
SCMDM & $p^{k-1}$ & all & first pass with null carry, detached & zero vector through fusion & 39{,}777{,}792 & 55{,}148{,}544 \\
\bottomrule
\end{tabular}
\end{table}

\paragraph{Step 0.}
At the first denoising step there is no previous step, and each method uses a fixed null carry, the one it sees in training.
Loopholing passes a zero vector through its layer norm, so that the embedding receives the layer norm's bias; in training, the same input occurs whenever the carry is dropped.
Relay does the same at 170M, where it is trained with the same carry dropout.
At 1.3B, Relay is trained without carry dropout, and its first training pass runs without carry, so its first denoising step skips the injection.
RCD and Soft-Masked leave the embedding unchanged at the first step.
SCMDM passes a zero probability vector through its projection and fusion, which is also how its first training pass is run; a zero vector of logits would instead encode the uniform distribution.
The convention matters: with a zero vector through the layer norm at the first step instead of a skip, the 1.3B Relay model drops from 19.0\% to 17.4\% on GSM8K ($p = 0.017$), although only one of 256 denoising steps changes.

\paragraph{Loopholing.}
Loopholing adds the normalized final hidden state of the previous step to the embedding at every position, $\tilde e^k_i = E(x^k_i) + \mathrm{LN}(\bar h^{k-1}_i)$.
The layer norm has $\epsilon = 10^{-5}$ and a scale and bias initialized to zero, so that the model starts identical to the model without carry; it adds $2d$ parameters.
The carried state $\bar h^{k-1}_i$ is the output of the coda before the output layer, and at 1.3B before the final RMSNorm.
In training, a first pass without gradient produces the carry, which is detached, and the loss is computed on a second pass that receives it.
For 10\% of the sequences, drawn anew at every update, the carry is replaced by zeros before the layer norm, so that these sequences receive only its bias; \citet{jo2025loopholing} drop the carry for whole batches instead.
At 170M, the first pass sees the same input as the second; at 1.3B, it runs on a more heavily masked copy, as for Relay.

\paragraph{Relay.}
Relay has the form, layer norm and parameter count of Loopholing, but it also trains the first pass: its computation graph is kept, so that the loss also trains the model to produce a carry that is useful at the next step.
At 170M, the first pass runs on a copy of the input in which each unmasked token is masked again with probability 1/24, at the same noise level and the same $S$, and the gradient flows through both passes.
As for Loopholing at 170M, the carried state is the coda output, and the carry is dropped for 10\% of the sequences.
At 1.3B, the carried state is the coda output after the final RMSNorm, and the first pass runs with $S = 4$ on a copy in which a further 1/24 of the unmasked positions are masked.
The gradient flows back through the prelude, the coda and the last two of the four loop iterations of that pass, and the carry is never dropped.
At 170M, we do not use the published training procedure of Relay, which trains on the model's own rollouts kept in a persistent buffer.
Our layer norm uses $\epsilon = 10^{-5}$, whereas \citet{relay2026} use $\epsilon = 10$.
The truncation of the 1.3B first pass to two loop iterations is separate from the truncation of \citet{relay2026} to $K = 2$ denoising steps, which our two passes satisfy.

\paragraph{RCD.}
RCD replaces the mask embedding at each masked position by a mixture with the expected embedding under the previous prediction, $\tilde e^k_i = (1 - \alpha_i)\, E(\texttt{[MASK]}) + \alpha_i \Delta_i$ with $\Delta_i = \sum_j p^{k-1}_{ij} E(j)$, and leaves unmasked positions unchanged.
The prediction $p^{k-1}_i$ puts no mass on \texttt{[MASK]}, nor at 1.3B on the padding rows, and the mixture weight depends only on its entropy, so RCD adds no parameters.
At 1.3B, $\alpha_i = H(p^{k-1}_i)/\log V$ with $V = 32{,}768$.
At 170M, $\alpha_i = 0.25\, H(p^{k-1}_i)/\log V$ with $V = 50{,}257$.
In training, as in the two-stage design of RCD, the carry comes from a frozen reference model without carry, and the loss is computed in a single pass.
At 170M, the reference is a frozen copy of the initial looped model, run on the same input at the same $S$, and the carry is applied on a random 80\% of updates.
At 1.3B, the reference is a looped model annealed separately with the same recipe and without carry, kept frozen in bf16 and run with $S = 4$.
At inference, the carry comes from the model's own prediction at the previous step in both settings.

\paragraph{Soft-Masked.}
Soft-Masked has the form of RCD with two changes: the expected embedding is taken over the three most probable tokens of $p^{k-1}_i$, renormalized, and the mixture weight is a gate with three learned scalars,
\begin{equation*}
\lambda_i = w_s\, \sigma\big(w_a(-H(p^{k-1}_i) - w_b)\big).
\end{equation*}
In training, a first pass without gradient produces the prediction, and the carry is used on a random 80\% of updates; the other updates are plain.
The gate starts closed, with $w_s \approx 10^{-6}$, so that the model starts identical to the model without carry.
At 170M, $w_a$ and $w_b$ start at the values of \citet{softmasked2025}, 6.66 and $-0.75$, and the three scalars are trained in their own AdamW group with learning rate $10^{-2}$ and are excluded from the EMA; after training, $w_s = 0.99969$, $w_a = 0.267$ and $w_b = -2.037$.
At 1.3B, those values would keep the gate shut ($\lambda_i \approx 1.8 \times 10^{-16}$ at the mean entropy of masked positions at inference), so we set them with the rule of \citet{softmasked2025} from the entropies of our model on the first training batch, which gives $w_a = 1.5193$ and $w_b = -3.2911$.
The 1.3B gate scalars are trained in their own AdamW group without weight decay at learning rate 50.
After training, $w_s = 0.79328$, $w_a = 0.3037$ and $w_b = -5.1325$.

\paragraph{SCMDM.}
SCMDM concatenates the token embedding with a linear projection of the previous prediction and maps the result back to width $d$ at every position, $\tilde e^k_i = W\, [E(x^k_i); U c^{k-1}_i]$, where $U$ and $W$ have no bias and there is no gate; this is the concatenation variant of \citet{scmdm2026}.
At 1.3B, $c^{k-1}_i = p^{k-1}_i$ at every position, unmasked ones included; at 170M, $c^{k-1}_i$ is the one-hot vector of the token at unmasked positions and $p^{k-1}_i$ at masked ones.
In both settings, $c^{k-1}_i$ puts no mass on \texttt{[MASK]}.
$W$ is initialized to $[I \mid 0]$ and $U$ from $\mathcal{N}(0, 0.02^2)$, so that the model starts identical to the model without carry.
In training, a first pass without gradient and with the null carry produces the prediction, and the loss is computed on a second pass that receives it; the carry is never dropped.
$U$ and $W$ add 39{,}777{,}792 parameters at 170M (23.3\%) and 55{,}148{,}544 at 1.3B (4.12\%), where $U$ reads the padded 32{,}832-dimensional prediction.
At inference, $U$ adds a matrix product of the size of the output layer to every denoising step, about 4.5 block passes at 170M and about 4\% of a forward pass at 1.3B, which our block-pass counts omit.

\subsection{Evaluation of the Pretrained Models}
\label{app:details-eval-pretrain}

All looped models in \cref{tab:pretraining,tab:prim-tasks} are evaluated with $S = 8$, with a new random loop start at every forward pass and without any carry.

\paragraph{Validation ELBO.}
We compute the training loss of \cref{app:details-objective} on 16.8M tokens of FineWeb-Edu validation documents in packed sequences of 2048 tokens, with the same documents and the same masks for every model, and report it in nats per token.

\paragraph{MATH.}
MATH averages the exact-match accuracy on six math word-problem tasks: ASDiv, four MAWPS subsets (\texttt{addsub}, \texttt{multiarith}, \texttt{singleop} and \texttt{singleq}) and SVAMP.
We prompt with five examples and a direct answer, without chain of thought.
The answer is a block of 24 masked tokens, which we unmask in 24 denoising steps, one token per step, with greedy decoding and confidence-ordered unmasking as for GSM8K (\cref{app:details-gsm8k}).
No state is carried between denoising steps: each step is a separate forward pass, in which a looped model starts its loop from a new truncated-normal draw.
Where a row is a mean over seeds, every seed is evaluated with these settings.

\paragraph{PRIM.}
PRIM averages the accuracy on five multiple-choice reasoning primitives of \citet{kapl2025do}, implemented after \citet{saunshi2024inductive}.
Two tasks copy real words or random-letter words, with 10 answer choices each (chance level 10\%), and three tasks assign variables at depth 0 in basic, code and math formats, with 5 answer choices each (chance level 20\%).
The prompt has five examples, and the chance level of PRIM is 16\%.

\paragraph{CORE and CORE Extended.}
CORE is the mean centered accuracy over the 22 tasks of the DCLM CORE suite \citep{li2024datacomp}: AGIEval LSAT-AR, ARC-Challenge, ARC-Easy, six BIG-bench tasks (CS algorithms, Dyck languages, language identification, operators, QA WikiData, repeat copy logic), BoolQ, CommonsenseQA, COPA, CoQA, HellaSwag (zero-shot and 10-shot), Jeopardy, LAMBADA, OpenBookQA, PIQA, SQuAD, Winograd and WinoGrande.
The centered accuracy of a task with random baseline $b$ is $(\mathrm{acc} - b)/(1 - b)$, so that chance maps to 0 and perfect accuracy to 1.
CORE Extended is the same mean over the 46 tasks of the extended suite, which contains the 22 CORE tasks.
We use the number of few-shot examples that the suite specifies for each task and one fixed draw of the examples.
Of the 22 CORE tasks, seven are zero-shot, one is 3-shot and 14 are 10-shot.
The tasks that are not multiple choice, such as LAMBADA, SQuAD, Jeopardy, CoQA and BIG-bench QA WikiData, are scored by exact match between a greedily generated continuation and the gold continuation.

\paragraph{Multiple-choice scoring.}
We score each answer choice of a multiple-choice task by a Monte Carlo estimate of the ELBO of the choice given the prompt.
Only the positions of the choice are masked, and the prompt stays visible.
Each sample draws a number $m$ uniformly from 1 to the length $L$ of the choice, masks a uniformly random set of $m$ of its positions and weights the loss by $L/m$; samples are drawn independently for each choice.
We use 16 samples per choice for CORE and CORE Extended and 64 for PRIM; for choices of at most three tokens, we instead compute the expectation exactly by enumerating all nonempty sets of masked positions.
For CORE and CORE Extended, we predict the choice with the highest estimate divided by its number of tokens, and for PRIM the choice with the highest unnormalized estimate.
Each noised input is scored on its own, so no carry enters this scoring.

\subsection{Generative Perplexity at 170M}
\label{app:details-genppl}

\paragraph{Sampler.}
For each model and setting, we draw 512 unconditional samples of 1024 tokens, starting from a fully masked sequence, with the ancestral sampler of MDLM (SUBS parameterization, log-linear noise schedule).
With $T$ denoising steps, the times $t_0 > t_1 > \dots > t_T$ are spaced linearly from 1 to $10^{-5}$.
At step $i$, each masked position stays masked with probability $t_{i+1}/t_i$, independently of the others, and otherwise receives a token sampled from the model's prediction, so that $1024/T$ tokens are unmasked per step in expectation, at random positions.
Unmasked tokens are never masked again.
The few masks left after the last step, about 0.01 per sample in expectation, are replaced by the end-of-sequence token.
The only sampling parameter is the nucleus-sampling threshold, applied at every position to the predicted distribution in fp64 at temperature 1; the carries use the predictions before nucleus filtering.
The network runs in fp32 and the sampler in fp64.
We sample from the EMA weights, with $S = 8$ and no loop-state reuse (40 block passes per step) or with $S = 2$ and 3SR (16 block passes per step).

\paragraph{3SR.}
With 3SR, the loop at step $k \ge 1$ starts from $h^{(0),k} = \alpha^k \odot h^{(S),k-1}$, which is \cref{eq:vertical} with the zero cold start of the 170M model.
Here $h^{(S),k-1}$ is the state after the last core iteration of the previous step, before the readout, kept in fp32 and without gradient.
Let $v^k$ be the fraction of unmasked positions in the input of step $k$.
For each position $i$, $\alpha^k_i = 1$ if it was already unmasked in the input of step $k - 1$, $\alpha^k_i = 0.6 + 0.3\, v^k$ if it is still masked, and $\alpha^k_i = 0.3\, v^k$ if it was unmasked at step $k - 1$.
The first step starts from zeros, and loop states are never passed between samples.
3SR depends only on the token ids, so it adds no forward pass.

\paragraph{Entropy matching.}
We score each sample with GPT-2 Large in fp32 and compute generative perplexity from the negative log-likelihood pooled over all tokens of the 512 samples.
The entropy of a sample is the unigram entropy of its 1024 token ids, averaged over the 512 samples.
$H^\star = 5.45$ nats is the same quantity for 512 real OpenWebText sequences.
For each model, $S$ and $T$, we sample with several nucleus-sampling thresholds, including at least one run on each side of $H^\star$.
We read off the generative perplexity at $H^\star$ by interpolating its logarithm linearly in entropy between the nearest run below $H^\star$ and the nearest run at or above it, and we never extrapolate.

\paragraph{Variability.}
Each value comes from one trained model and one set of samples.
Over three sampling seeds, the read-offs of 55 cells at $S = 8$ vary by a median of 2.1\% (range 0.1--5.0\%; maximum minus minimum over mean).

\subsection{GSM8K at 1.3B}
\label{app:details-gsm8k}

\paragraph{Protocol.}
We evaluate on all 1{,}319 test problems with 8-shot chain-of-thought prompts and strict answer matching.
After the prompt, the model generates 256 tokens in $T = 256$ denoising steps, one token per step.
At each step, we compute the predicted distribution at every masked position, with \texttt{[MASK]} and the padding rows excluded, and unmask the position whose most probable token has the highest probability, filling it with that token.
Unmasked tokens are never masked again, and we use no temperature, nucleus filtering or sampling noise.
The network runs in bf16.
Each model is annealed with three seeds; we report the mean and standard deviation over seeds and test differences with a two-sided $t$-test over the per-seed differences, with two degrees of freedom.

\paragraph{Carry conventions.}
Each model is evaluated with the horizontal carry it was trained with and with its step-0 input (\cref{tab:carries}).
At every step, the carry comes from the model's own forward pass at the previous step; for RCD, this source differs from training, where the carry came from the frozen reference model.
Soft-Masked uses its trained gate.
Relay's first pass in training sees a further 1/24 of the unmasked positions masked, a larger difference than between consecutive steps at evaluation, where one step unmasks one of 256 generated tokens.
Without loop-state reuse, the loop starts from a new truncated-normal draw (\cref{app:details-arch}) at every denoising step.
With full loop-state reuse, the loop at step $k$ starts from $h^{(S),k-1}$, the state after the last core iteration of the previous step and before the readout, and the first step starts from a new draw.
Reuse is applied at inference only, to models trained with random loop starts, and together with the horizontal carry of each model.

\subsection{How Fast the Loop Settles}
\label{app:details-tail}

\Cref{tab:tail} measures how far the loop state $h^{(i)}$ still moves after $i$ loop iterations, $\mathrm{tail}(i) = \max_{j > i} d(h^{(i)}, h^{(j)})$, where $d$ is the L2 distance at each position, averaged over positions.
Because it takes the maximum over all later iterations, $\mathrm{tail}(i)$ measures the whole remaining movement, not only the next update, and at $i{=}46$ it is the width of the orbit on which the loop settles.
For the relative numbers, the distance at each position is divided by that position's norm in $h^{(47)}$ of the cold run (on average 213 at 170M and 256 at 1.3B), and the ratios are averaged over positions.
The maximum is taken on the relative distance, and the absolute distance is reported at the same $j$, which need not be the last iteration.
Absolute distances depend on the width of each model, 768 at 170M and 1536 at 1.3B, and are not comparable across the two models.

We use the looped models without horizontal carry, at 170M on OpenWebText and at 1.3B after the anneal, and four sequences, of 1024 tokens from the OpenWebText validation set and of 2048 tokens from FineWeb-Edu.
We mask each token with probability 0.9 and decode for 16 denoising steps at $S{=}2$, unmasking at each step the one token per sequence with the most confident prediction; the exit state of the last step is the carried state.
At the next denoising step, with about 88\% of the tokens still masked, we run the loop for 48 iterations, once from the carried state (full reuse) and once from a cold start, the initialization used in training: zeros at 170M and a random draw at 1.3B.
All other randomness is fixed, so the two runs differ only in their start.
At 1.3B, two further random draws and a start from zeros give the same remaining movement as the cold start to within 0.06\% of the norm at every iteration.
The cold start first moves no more than the carried state does at $i{=}0$ after 19 iterations at 170M and 20 at 1.3B, or after 20 and 21 on the relative numbers.
We measure at this single point of the denoising trajectory.
These measurements describe only how the loop state converges; how this translates into the model's predictions, and into sample quality or accuracy, is not measured here, so the downstream effect of the carried state is given by the results of \cref{sec:results-genppl,sec:results-gsm8k}, not by \cref{tab:tail}.

\section{Iso-Compute Comparison at 370M}
\label{app:iso-compute}

\Cref{tab:isocompute-370m} compares the 370M models of \cref{tab:pretraining} with iso-compute variants.
Each model is trained with three seeds; \cref{tab:seeds-370m} gives the mean and standard deviation over seeds.

\paragraph{Iso-compute models.}
We measure training compute in block passes.
In a looped model, the number of loop iterations $S$ is drawn per sequence with mean $\bar S$, and only the last $\min(S, b)$ iterations receive gradients, so a training token costs $n_p + \bar S n_r + n_c$ forward block passes but fewer backward ones; in a non-looped model, every forward block pass has a backward one.
Our looped model ($\bar S = 8$, $b = 4$) performs 40 forward block passes per token, against 12 for the non-looped model, so the iso-compute non-looped model is trained on $3.3\times$ the tokens (98.7B instead of 29.6B).
We also train two iso-compute looped models with $\bar S = 4$ (24 forward block passes per token) and $b = 2$ or $4$ on 49.3B tokens; they trade loop iterations for training tokens and, like the other looped models, are evaluated with $S = 8$.
All iso-compute models thus perform the same number of forward block passes during training as our looped model, and at least as many backward ones.
Per token, the backward block passes of our looped model amount to 59\% of its forward ones, against 100\% for the non-looped model and 65\% and 87\% for the iso-compute looped models ($b = 2$ and $4$), so over training these perform $1.68\times$, $1.10\times$ and $1.47\times$ as many backward block passes as our looped model.
Each iso-compute model therefore receives at least as much training compute as our looped model.

\paragraph{Results.}
The looped model is ahead of both non-looped models on ELBO, MATH, PRIM and CORE-20 for every seed.
The iso-compute non-looped model lowers the ELBO from 3.128 to 3.061, less than half of the way to the looped model (2.977), and raises MATH, PRIM and CORE-20 by less than one point each.
The looped models with a mean of four loop iterations reach a slightly lower ELBO (2.971 and 2.962 against 2.977) and similar task scores (MATH 6.0 and 6.8 against 7.2, CORE-20 14.7 and 15.0 against 15.2), all well above both non-looped models.

\begin{table}[h]
\caption{370M models: means over three training seeds (standard deviations in \cref{tab:seeds-370m}).
Tokens are training tokens and passes the block passes per token at the mean loop count; all rows but the first have the same training compute, tokens $\times$ passes.
Loops gives the mean training loop count and the number of final iterations that receive gradients.
All looped models are evaluated with $S{=}8$. Columns as in \cref{tab:pretraining,tab:prim-tasks}, except CORE-20, the CORE suite without its two HellaSwag tasks; bold marks the best value per column.}
\label{tab:isocompute-370m}
\centering
\small
\setlength{\tabcolsep}{5pt}
\ifdefined\vawidth\else\newlength{\vawidth}\fi
\settowidth{\vawidth}{Variable assignment}
\setlength{\vawidth}{\dimexpr(\vawidth-4\tabcolsep)/3\relax}
\begin{tabular}{lrrcrrrrrrrrr}
\toprule
&&&&&& \multicolumn{2}{c}{Copying} & \multicolumn{3}{c}{Variable assignment} && \\
\cmidrule(lr){7-8} \cmidrule(lr){9-11}
Model & Tokens & Passes & Loops & ELBO & MATH & words & letters & \makebox[\vawidth][r]{basic} & \makebox[\vawidth][r]{code} & \makebox[\vawidth][r]{math} & PRIM & CORE-20 \\
\midrule
Non-looped & 29.6B & 12 & -- & 3.128 & 3.5 & 8.9 & 5.9 & 27.0 & 43.3 & 39.5 & 24.9 & 11.2 \\
\quad iso-compute & 98.7B & 12 & -- & 3.061 & 4.0 & 9.8 & 5.2 & 26.8 & 45.5 & 39.1 & 25.3 & 11.9 \\
Looped & 29.6B & 40 & 8 / 4 & 2.977 & \textbf{7.2} & \textbf{22.9} & \textbf{26.6} & 65.3 & 98.7 & 95.7 & \textbf{61.9} & \textbf{15.2} \\
\quad mean 4, last 2 & 49.3B & 24 & 4 / 2 & 2.971 & 6.8 & 13.8 & 17.4 & \textbf{73.8} & 98.7 & 95.4 & 59.8 & 14.7 \\
\quad mean 4, last 4 & 49.3B & 24 & 4 / 4 & \textbf{2.962} & 6.0 & 20.2 & 17.5 & 63.1 & \textbf{99.6} & \textbf{97.9} & 59.7 & 15.0 \\
\bottomrule
\end{tabular}
\end{table}

\begin{table}[h]
\caption{370M models: mean $\pm$ standard deviation over three training seeds (rows as in \cref{tab:isocompute-370m}).}
\label{tab:seeds-370m}
\centering
\small
\setlength{\tabcolsep}{4pt}
\begin{tabular}{l*{4}{r@{\,$\pm$\,}l}}
\toprule
Model & \multicolumn{2}{c}{ELBO} & \multicolumn{2}{c}{MATH} & \multicolumn{2}{c}{PRIM} & \multicolumn{2}{c}{CORE-20} \\
\midrule
Non-looped & 3.128 & 0.003 & 3.5 & 0.7 & 24.9 & 1.7 & 11.2 & 0.2 \\
\quad iso-compute & 3.061 & 0.005 & 4.0 & 0.8 & 25.3 & 5.5 & 11.9 & 2.4 \\
Looped & 2.977 & 0.002 & 7.2 & 0.9 & 61.9 & 6.9 & 15.2 & 0.3 \\
\quad mean 4, last 2 & 2.971 & 0.002 & 6.8 & 1.1 & 59.8 & 1.3 & 14.7 & 1.7 \\
\quad mean 4, last 4 & 2.962 & 0.001 & 6.0 & 0.5 & 59.7 & 4.3 & 15.0 & 0.6 \\
\bottomrule
\end{tabular}
\end{table}

\section{Looped and Non-Looped Models at 170M}
\label{app:owt-base}

The looped model of \cref{sec:results-genppl} is iso-compute with a 1M-step MDLM: it performs the same number of forward block passes during training and fewer backward ones (\cref{app:details-owt}).
As the non-looped reference, we use the released MDLM OpenWebText checkpoint \citep{sahoo2024mdlm}, which has the same width and objective and was trained for 1.11M steps with the same batch size.
\Cref{tab:owt-base} compares the two models.
The looped model reaches a lower bound on validation perplexity and a lower entropy-matched generative perplexity at every number of denoising steps.

\begin{table}[h]
\caption{The 170M looped model ($S{=}8$, 300K steps) against the released non-looped MDLM (1.11M steps) on OpenWebText.
Validation perplexity is the bound given by the negative ELBO on the OpenWebText validation split ($\downarrow$); generative perplexity is entropy-matched at $H^\star$ ($\downarrow$), with columns as in \cref{tab:genppl-looped}.}
\label{tab:owt-base}
\centering
\small
\begin{tabular}{lrrrrrrrrr}
\toprule
& & \multicolumn{8}{c}{Generative perplexity, denoising iterations $T$} \\
\cmidrule(lr){3-10}
Model & Val.\ PPL & 8 & 16 & 32 & 64 & 128 & 256 & 512 & 1024 \\
\midrule
MDLM (non-looped) & 22.91 & 190.6 & 93.4 & 64.4 & 55.0 & 53.0 & 53.1 & 55.8 & 52.2 \\
Looped & \textbf{21.46} & \textbf{185.9} & \textbf{86.2} & \textbf{58.9} & \textbf{52.1} & \textbf{49.9} & \textbf{49.2} & \textbf{49.9} & \textbf{49.3} \\
\bottomrule
\end{tabular}
\end{table}

\section{Carry Methods on the Non-Looped Model at 170M}
\label{app:nonlooped}

\begin{figure}[h]
\centering
\includegraphics[width=\textwidth]{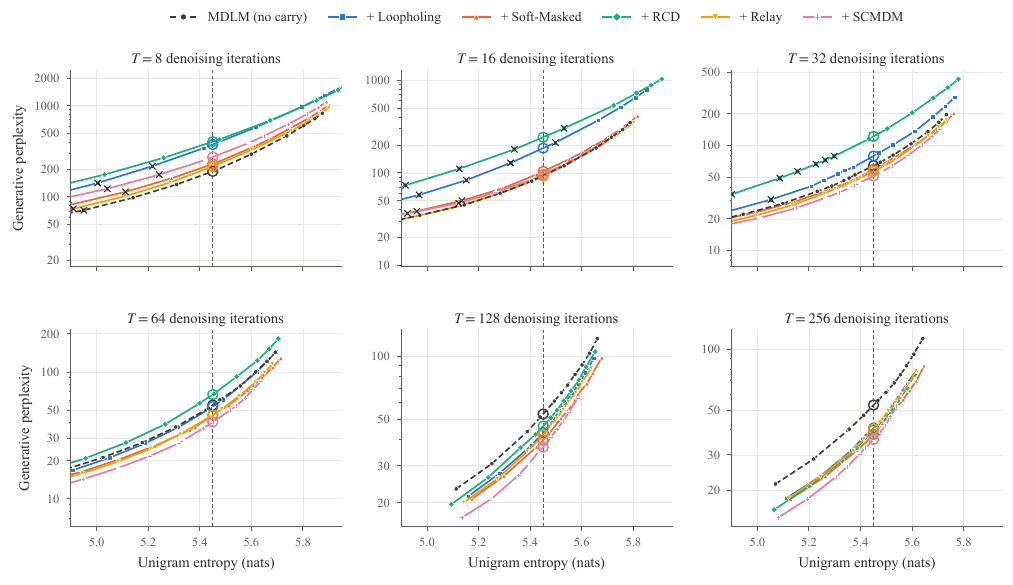}
\caption{As \cref{fig:genppl-looped-grid}, for 170M non-looped models with carry methods; rings mark the values in \cref{tab:genppl-nonlooped}.}
\label{fig:genppl-nonlooped-grid}
\end{figure}

Before adding the carries to the looped model, we reproduce each of them on the non-looped MDLM, starting from the released MDLM checkpoint, and evaluate it as in \cref{sec:results-genppl} (\cref{tab:genppl-nonlooped,fig:genppl-nonlooped-grid}).
For Soft-Masked we evaluate the checkpoint released by its authors.
The original papers report generative perplexity at fixed sampling settings rather than at a matched entropy, but the points reported for MDLM, Soft-Masked \citep{softmasked2025} and SCMDM \citep{scmdm2026}, together with their entropies, lie on our curves for the same number of denoising steps, within 1--8\%.
Loopholing reports the generative perplexity of its continued-training models without their entropy; for it, our model reaches a validation perplexity of 21.86 after 50K steps, against 21.91 reported by \citet{jo2025loopholing}.

\paragraph{Training lengths.}
We continue training for 50K steps with every carry except SCMDM: this is the length of the released Soft-Masked checkpoint, which continues MDLM at the same compute as 100K steps of standard training, and one of the continued-training lengths reported for Loopholing.
For SCMDM we use the post-training budget of its authors, 3.25B tokens (6.2K steps).
The looped models are trained with the same lengths.

\begin{table*}[t]
\caption{Entropy-matched generative perplexity ($\downarrow$) of 170M non-looped MDLMs with carry methods on OpenWebText (12 block passes per iteration).
Columns as in \cref{tab:genppl-looped}. Bold marks the best value per column.}
\label{tab:genppl-nonlooped}
\centering
\small
\begin{tabular}{lrrrrrrrr}
\toprule
& \multicolumn{8}{c}{Denoising iterations $T$} \\
\cmidrule(lr){2-9}
Model & 8 & 16 & 32 & 64 & 128 & 256 & 512 & 1024 \\
\midrule
MDLM (no carry) & \textbf{190.6} & 93.4 & 64.4 & 55.0 & 53.0 & 53.1 & 55.8 & 52.2 \\
+ Loopholing & 375.6 & 185.3 & 79.4 & 53.4 & 43.2 & 40.8 & 39.3 & 38.3 \\
+ Soft-Masked & 229.4 & 103.8 & 59.4 & 45.6 & 39.8 & 37.9 & 37.3 & 35.8 \\
+ RCD & 403.5 & 243.1 & 122.1 & 66.4 & 46.4 & 39.9 & 38.0 & 36.0 \\
+ Relay & 216.1 & \textbf{92.7} & 56.7 & 45.9 & 42.2 & 40.3 & 40.5 & 40.2 \\
+ SCMDM & 273.5 & 96.6 & \textbf{51.3} & \textbf{40.4} & \textbf{36.8} & \textbf{35.8} & \textbf{36.4} & \textbf{34.3} \\
\bottomrule
\end{tabular}
\end{table*}

\section{Teacher-Forced Likelihood at 170M}
\label{app:teacher-forced}

The OpenWebText models of \cref{sec:results-genppl} are evaluated by generative perplexity, and we would like to evaluate the vertical carry also on a task that is not based on sampling.
The ELBO cannot serve this purpose: its standard Monte Carlo estimate scores each noised input on its own, so a carry between denoising steps never enters it.
As a substitute, we use an ad hoc teacher-forced likelihood.
It is not the ELBO used for training and validation, and its values are not comparable to validation perplexities.
We unmask each of 256 OpenWebText validation sequences over 256 steps, in a random order that is fixed per sequence and shared by all models.
At each step, the model sees the true tokens revealed so far and is scored by its negative log-likelihood on the tokens revealed at that step, so that every token is scored exactly once; we report the mean over all tokens.
A similar replay of an unmasking trajectory with the true tokens is used by \citet{turok2026duel} to compute exact likelihoods under a deterministic unmasking rule; we use it with a random order, so that the carry acts between steps.
Since it involves no sampling, this measure cannot reward repetition or low-entropy samples.
With 3SR, the loop state passes from each step to the next as during sampling, and the first step, which has no previous loop state, runs at $S = 8$.

\Cref{tab:teacher-forced} gives the result for the looped model without horizontal carry.
With 3SR at $S = 1$, the model is within 0.004 nats of the model without vertical carry at $S = 4$ while using $1.98\times$ fewer block passes.
At $S = 2$, it lies between the model without vertical carry at $S = 4$ and at $S = 8$, at about $S = 6$ by interpolation, again with roughly half the block passes.
At $S = 1$, the vertical carry recovers 86\% of the likelihood gained by going from $S = 1$ to $S = 8$ without it.

\begin{table}[h]
\caption{Teacher-forced negative log-likelihood (nats per token, $\downarrow$) of the 170M looped model without horizontal carry on 256 OpenWebText validation sequences, each unmasked in random order over 256 steps, without vertical carry and with 3SR loop-state reuse.
Block passes ($8 + 4S$ per step) are given per denoising step and per sequence; with 3SR, the first step runs at $S{=}8$.}
\label{tab:teacher-forced}
\centering
\small
\begin{tabular}{lrrrr}
\toprule
& & & \multicolumn{2}{c}{Block passes} \\
\cmidrule(lr){4-5}
Vertical carry & $S$ & NLL & per step & per sequence \\
\midrule
None & 1 & 3.576 & 12 & 3{,}072 \\
 & 2 & 3.342 & 16 & 4{,}096 \\
 & 4 & 3.187 & 24 & 6{,}144 \\
 & 8 & 3.128 & 40 & 10{,}240 \\
\midrule
3SR & 1 & 3.191 & 12 & 3{,}100 \\
 & 2 & 3.151 & 16 & 4{,}120 \\
\bottomrule
\end{tabular}
\end{table}

\section{Controls for Loop-State Reuse at 1.3B}
\label{app:reuse-controls}

Two controls show that the gain from loop-state reuse in \cref{sec:results-gsm8k} comes from the sequence's own loop state.
Without reuse, the loop starts from a fresh random draw at every step; starting it from zeros instead, without reuse, never changes accuracy significantly, whereas reuse improves on the zero start by 4.3, 13.0 and 17.4 points at $S{=}8$, 4 and 2.
Conversely, starting each sequence's loop from the final state of a different sequence is worse than not reusing at all.
The same holds for 3SR in the 170M setting, both for generative perplexity and for teacher-forced likelihood, so content controls run independently in both settings agree on long-form generation.
With reuse, fewer generations collapse into repeating a sentence until the token limit before the arithmetic is finished: for the model without horizontal carry, such generations drop from 200 to 138 of the 1{,}319 problems, and accuracy on the remaining generations also rises.

\section{Additional Results}
\label{app:results}

\begin{table}[t]
\caption{\textbf{Horizontal carries improve over the looped model without carry, and the vertical carry improves every model, even with fewer loop iterations.}
GSM8K accuracy (\%, $\uparrow$; 8-shot chain-of-thought, strict match, 1{,}319 problems; greedy decoding with one token unmasked per denoising iteration, 256 iterations) of 1.3B looped models after math annealing, as mean $\pm$ standard deviation over three seeds of the anneal.
Each row adds a carry method, trained during the anneal.
Columns vary loop-state reuse, where the loop's exit state at one denoising iteration initializes the loop at the next, and the number of loop iterations $S$; block passes per denoising iteration ($8 + 8S + 8$) are in parentheses.
Bold marks the best mean in each row; $^\dagger$ marks $p<0.05$ against the row's no-reuse value at $S{=}8$ ($t$-test over the per-seed differences).}
\label{tab:gsm8k}
\centering
\small
\setlength{\tabcolsep}{3pt}
\begin{tabular}{lrrrr}
\toprule
& No reuse & \multicolumn{3}{c}{Full loop-state reuse} \\
\cmidrule(lr){2-2} \cmidrule(lr){3-5}
Model & $S{=}8$ & $S{=}8$ & $S{=}4$ & $S{=}2$ \\
& \scriptsize(80) & \scriptsize(80) & \scriptsize(48) & \scriptsize(32) \\
\midrule
Looped (no carry) & 15.9{\scriptsize$\pm$0.8} & \textbf{22.4}{\scriptsize$\pm$1.2}$^\dagger$ & 20.8{\scriptsize$\pm$1.4}$^\dagger$ & 19.1{\scriptsize$\pm$1.3}$^\dagger$ \\
+ Loopholing & 15.3{\scriptsize$\pm$0.9} & 20.7{\scriptsize$\pm$1.1}$^\dagger$ & \textbf{21.1}{\scriptsize$\pm$0.4}$^\dagger$ & 18.5{\scriptsize$\pm$1.3}\phantom{$^\dagger$} \\
+ Soft-Masked & 17.7{\scriptsize$\pm$0.6} & \textbf{21.8}{\scriptsize$\pm$0.7}$^\dagger$ & 20.7{\scriptsize$\pm$0.4}$^\dagger$ & 20.2{\scriptsize$\pm$1.7}\phantom{$^\dagger$} \\
+ RCD & 19.7{\scriptsize$\pm$0.7} & \textbf{22.8}{\scriptsize$\pm$1.5}$^\dagger$ & 21.9{\scriptsize$\pm$1.0}$^\dagger$ & 19.9{\scriptsize$\pm$0.8}\phantom{$^\dagger$} \\
+ Relay & 18.2{\scriptsize$\pm$0.7} & \textbf{21.9}{\scriptsize$\pm$0.8}$^\dagger$ & 21.3{\scriptsize$\pm$0.5}$^\dagger$ & 20.4{\scriptsize$\pm$0.9}\phantom{$^\dagger$} \\
+ SCMDM & 21.2{\scriptsize$\pm$0.8} & \textbf{24.0}{\scriptsize$\pm$1.0}$^\dagger$ & \textbf{24.0}{\scriptsize$\pm$0.5}$^\dagger$ & 23.1{\scriptsize$\pm$0.6}\phantom{$^\dagger$} \\
\bottomrule
\end{tabular}
\end{table}

\Cref{tab:gsm8k} gives the GSM8K accuracies of \cref{sec:results-gsm8k} at the numbers of loop iterations discussed there, with standard deviations over the three seeds and tests against each model without loop-state reuse at $S{=}8$.

\begin{figure}[h]
\centering
\includegraphics[width=\textwidth]{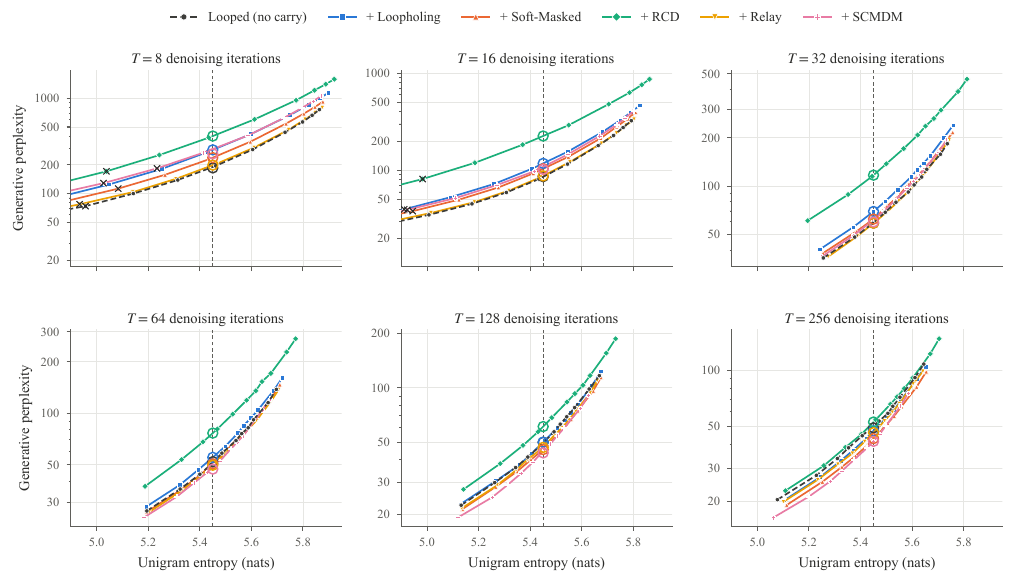}
\caption{Generative perplexity against unigram entropy for 170M looped models on OpenWebText ($S{=}8$, no loop-state reuse), from 8 to 256 denoising iterations.
Each curve sweeps the nucleus-sampling threshold. The dashed line marks $H^\star$, rings the values read off at $H^\star$ (\cref{tab:genppl-looped}), and crosses settings where more than 25\% of samples are degenerate.}
\label{fig:genppl-looped-grid}
\end{figure}

\begin{figure}[h]
\centering
\includegraphics[width=\textwidth]{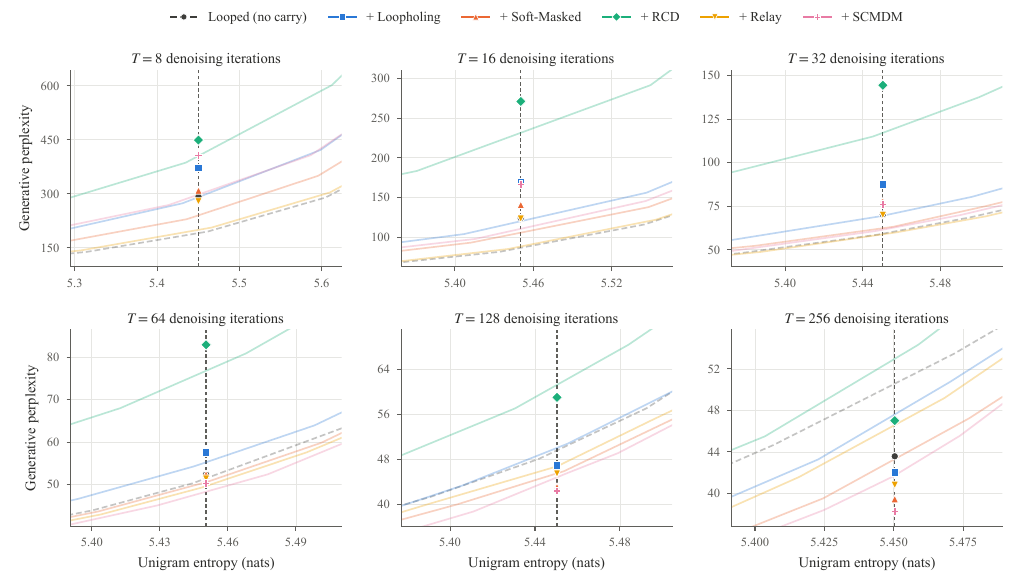}
\caption{As \cref{fig:genppl-looped-grid}, for the same 170M looped models sampled at $S{=}2$ with 3SR loop-state reuse, around $H^\star$ on a linear scale.
Markers give the values read off at $H^\star$ (\cref{tab:genppl-looped}, right), and light lines show the same models at $S{=}8$ without reuse (\cref{fig:genppl-looped-grid}).}
\label{fig:genppl-3sr-grid}
\end{figure}

\section{Loop-State Reuse Rules Across Settings}
\label{app:reuse}

For unconditional generation, our evidence favors 3SR.
It beats full reuse with both looped architectures we train on OpenWebText: our 170M model (43.6 vs.\ 49.0 generative perplexity at $S{=}2$, read off at $H^\star$ as in \cref{tab:genppl-looped}, and better in all 15 combinations of loop iterations and denoising iterations we test), and a smaller model with the looped module of our 1.3B model.
For GSM8K at 1.3B, full reuse is better: for one seed of the looped model without horizontal carry, 18.3\% vs.\ 10.3\% accuracy at $S{=}2$, with no significant difference at $S{=}8$.
A definite conclusion would require controlled ablations, which we leave to future work.

\section{Comparison with CoFRe}
\label{app:cofre}

\begin{figure}[p]
\centering
\includegraphics[width=\textwidth]{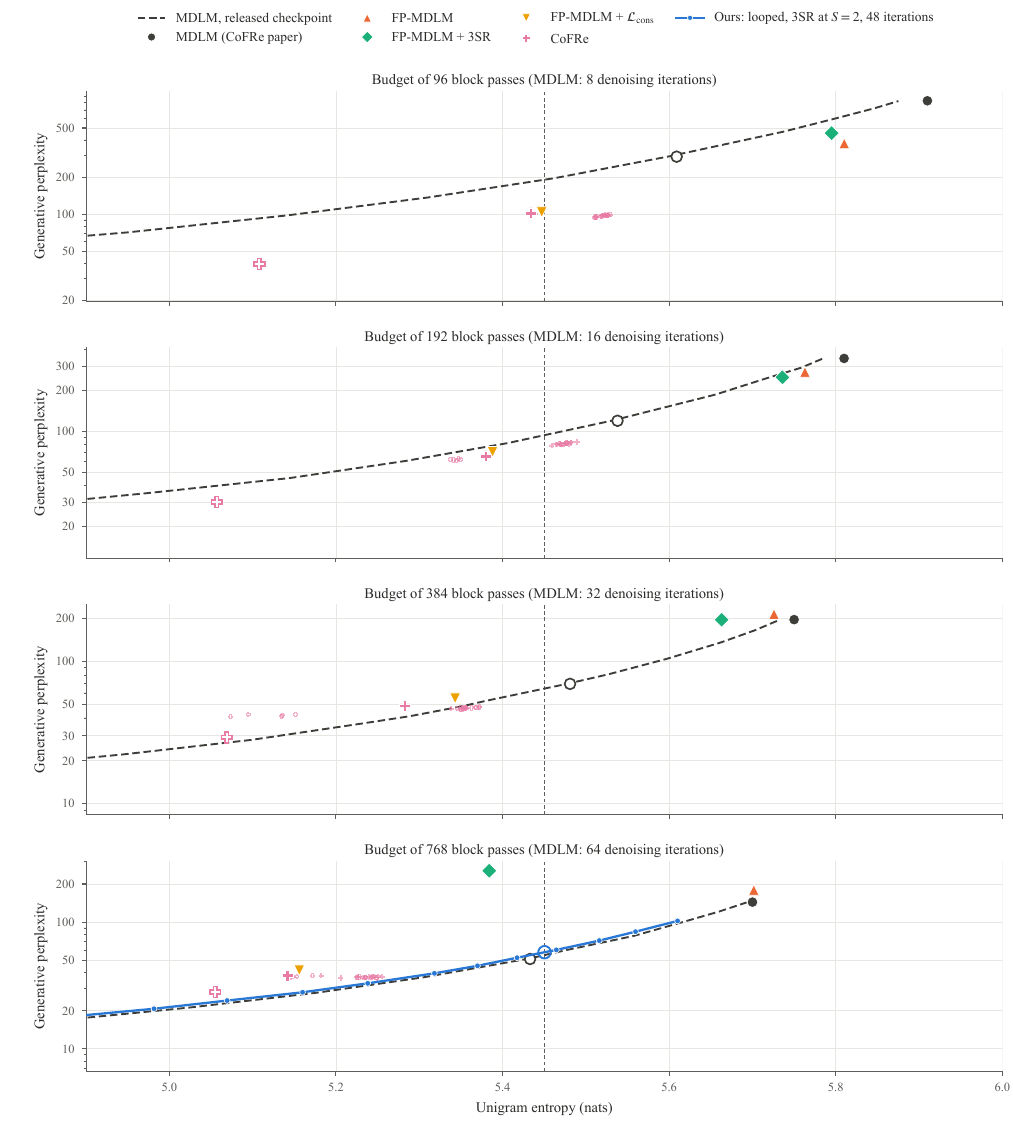}
\caption{Generative perplexity and unigram entropy reported in the CoFRe paper \citep{cofre2026} (markers), one panel per compute budget in block passes, against the released MDLM checkpoint \citep{sahoo2024mdlm} evaluated with our pipeline (dashed curve); MDLM's 12 blocks make a budget of 96 equal to 8 denoising iterations.
The only model of ours is the solid curve in the bottom panel: our looped model with 3SR at $S{=}2$ and 48 denoising iterations, which uses the same 768 block passes; its ring marks the value read off at $H^\star$.
Large filled markers are the paper's main results, hollow markers its nucleus-sampling ($p{=}0.9$) rows, and small hollow markers its 3SR coefficient ablations.
CoFRe and we use the same released MDLM checkpoint, and all MDLM points reported by CoFRe agree with our curve within 4\%.
Points at different entropies are compared through the curve at the same entropy; the vertical line marks $H^\star$.}
\label{fig:cofre-reported}
\end{figure}

\Cref{fig:cofre-reported} places the operating points reported by CoFRe \citep{cofre2026} in the plane of generative perplexity and entropy used throughout this paper, next to the released MDLM checkpoint that CoFRe uses as its baseline.
All points are the paper's own numbers; the MDLM curve is our evaluation of the public checkpoint, and the MDLM points of the paper lie on it.
CoFRe's gains over MDLM appear with few denoising iterations: at 96 and 192 block passes, which give MDLM 8 and 16 iterations, that is, 64 or more tokens per iteration, all of its looped variants lie below the MDLM curve.
The paper reports no budget above 768 block passes, that is, none at which MDLM reveals fewer than 16 tokens per iteration.
At 768 block passes, our looped model with 3SR at $S{=}2$ lies below CoFRe's points at the same entropy (\cref{fig:cofre-reported}, bottom).
Seen as a trade-off between the cost of generation and the quality of its output, CoFRe thus targets the low-cost end, where few denoising iterations must suffice, whereas we target the high-quality end, with at most 8 tokens per iteration, where samples are good and answers correct.

We also tried to compare with LoopMDM \citep{lee2026loopmdm}, which also trains looped models on OpenWebText, but this was not possible: the paper reports generative perplexity without the entropy of the samples, the scoring model or the sampling settings, and its models are not released.

\end{document}